%% file: main.tex
\documentclass[10pt,twocolumn,letterpaper]{article}
\usepackage[pagenumbers]{cvpr}
\input{preamble}
\usepackage[pagebackref,breaklinks,colorlinks,allcolors=thulink]{hyperref}

\title{Gae-WAM: Aligning Visual and Action Predictions through \\ Geometric Action Effects}

\begin{document}
\twocolumn[{%
  \vspace*{-2.6em}%
  \noindent\includegraphics[height=0.95cm]{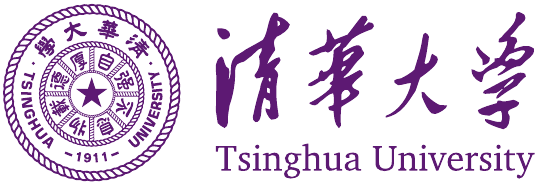}\\[-3pt]
  {\color{thupurple}\rule{\textwidth}{0.9pt}}\par
  \vspace{0.55em}
  \begin{center}
    {\sffamily\bfseries\fontsize{15}{18.5}\selectfont \thetitle\par}
    \vspace{0.5em}
    {\sffamily\bfseries\fontsize{10}{12.5}\selectfont
      Zhirui Sun$^{1,*}$ \quad Qin Wan$^{1,*}$ \quad Xulong Bai$^{1}$ \quad Chubin Zhang$^{1}$ \quad Jianan Wang$^{2}$ \quad Yansong Tang$^{1,\dagger}$\par}
    \vspace{0.25em}
    {\sffamily\fontsize{9}{11}\selectfont $^{1}$Tsinghua University \qquad $^{2}$Astribot\par}
    \vspace{0.15em}
    {\sffamily\fontsize{8}{10}\selectfont $^{*}$Equal contribution \qquad $^{\dagger}$Corresponding author\par}
  \end{center}
  \vspace{0.25em}
  \begin{thuabstract}[\textbf{Project Page:} \url{https://sunzr25.github.io/GaeWAM/}]
    \input{sections/00_abstract}
  \end{thuabstract}
  \vspace{0.2em}
  \input{sections/00_figure1}
  \vspace{0.35em}
}]

\input{sections/01_introduction}
\input{sections/02_related_work}
\input{sections/03_method}

\input{sections/04_experiments}
\input{sections/05_conclusion}
\FloatBarrier

{\small
\bibliographystyle{ieeenat_fullname}
\bibliography{references}
}

\clearpage
\onecolumn
\appendix
\setcounter{figure}{0}
\setcounter{table}{0}
\setcounter{equation}{0}
\renewcommand{\thefigure}{S\arabic{figure}}
\renewcommand{\thetable}{S\arabic{table}}
\renewcommand{\theequation}{S\arabic{equation}}
\renewcommand{\theHfigure}{S\arabic{figure}}
\renewcommand{\theHtable}{S\arabic{table}}
\renewcommand{\theHequation}{S\arabic{equation}}
\renewcommand{\topfraction}{0.9}
\renewcommand{\textfraction}{0.05}
\renewcommand{\floatpagefraction}{0.8}
\begin{center}
{\sffamily\Large\bfseries\color{thupurple} \thetitle}\\[0.45em]
{\sffamily\large\bfseries Supplementary Material}
\end{center}
{\color{thupurple}\rule{\textwidth}{0.6pt}}\par
\vspace{0.8em}
\input{sections/appendix}

\end{document}

%% file: preamble.tex
\usepackage[T1]{fontenc}
\usepackage[utf8]{inputenc}
\usepackage[scale=0.92]{tgheros}
\usepackage{amsmath,amssymb,booktabs,multirow,array,mathtools}
\usepackage{graphicx}
\usepackage{colortbl}
\usepackage{microtype}
\usepackage{url}
\usepackage{enumitem}
\usepackage{float}
\usepackage{placeins}
\usepackage{adjustbox}
\usepackage{pifont}
\usepackage{tcolorbox}

\definecolor{thupurple}{RGB}{102, 8, 116}
\definecolor{thulink}{RGB}{143, 106, 168}
\definecolor{thuabstractbg}{RGB}{246, 240, 247}
\definecolor{oursrow}{RGB}{236,245,227}

\makeatletter
\def\cvprsection{\@startsection {section}{1}{\z@}
   {-10pt plus -2pt minus -2pt}{6pt} {\sffamily\large\bfseries\color{thupurple}}}
\def\cvprsubsection{\@startsection {subsection}{2}{\z@}
   {-8pt plus -2pt minus -2pt}{4pt} {\sffamily\fontsize{11}{13}\selectfont\bfseries\color{thupurple}}}
\def\cvprsubsubsection{\@startsection {subsubsection}{3}{\z@}
   {-6pt plus -2pt minus -2pt}{3pt} {\sffamily\normalsize\bfseries\color{thupurple}}}
\makeatother

\newenvironment{thuabstract}[1][]{%
  \begin{tcolorbox}[
    colback=thuabstractbg,
    colframe=thuabstractbg,
    arc=7pt,
    boxrule=0pt,
    left=12pt,
    right=12pt,
    top=6.5pt,
    bottom=6.5pt,
    width=\textwidth
  ]%
  \begin{center}
    {\sffamily\bfseries\normalsize\color{thupurple} Abstract}
  \end{center}
  \vspace{-0.45em}
  \small
  \setlength{\parindent}{0pt}%
  \def\thu@projlinks{#1}%
}{%
  \ifx\thu@projlinks\@empty\else
    \par\vspace{0.45em}
    {\sffamily\footnotesize \thu@projlinks\par}
  \fi
  \end{tcolorbox}
}

\graphicspath{{figures/}}

%% file: sections/00_abstract.tex
World action models (WAMs) use future visual prediction to support robot action learning.
Complete future observations contain object motion, backgrounds, and textures, but not all of this information is directly relevant to action selection.
How can action prediction emphasize task-relevant information in visual predictions?
We propose \textbf{Gae-WAM}, a WAM architecture that connects visual and action predictions through a shared representation of camera-relative target projection changes and estimated world-frame target displacement.
Modeling these changes as \emph{geometric action effects} brings object-focused information from visual predictions into action-side supervision without substantial additional inference overhead.
We find that geometric action effect modeling is effective for robot manipulation.
We compare Gae-WAM with other methods on multiple simulation benchmarks and Astribot S1 real-world tasks.
Gae-WAM achieves higher aggregate success, with gains under camera-viewpoint and spatial-configuration changes.
Shared-representation and training-objective ablations support the contributions of geometric references and cross-branch consistency to manipulation performance.

%% file: sections/00_figure1.tex
\begin{center}
\centering
\captionsetup{type=figure}
\includegraphics[width=0.87\textwidth]{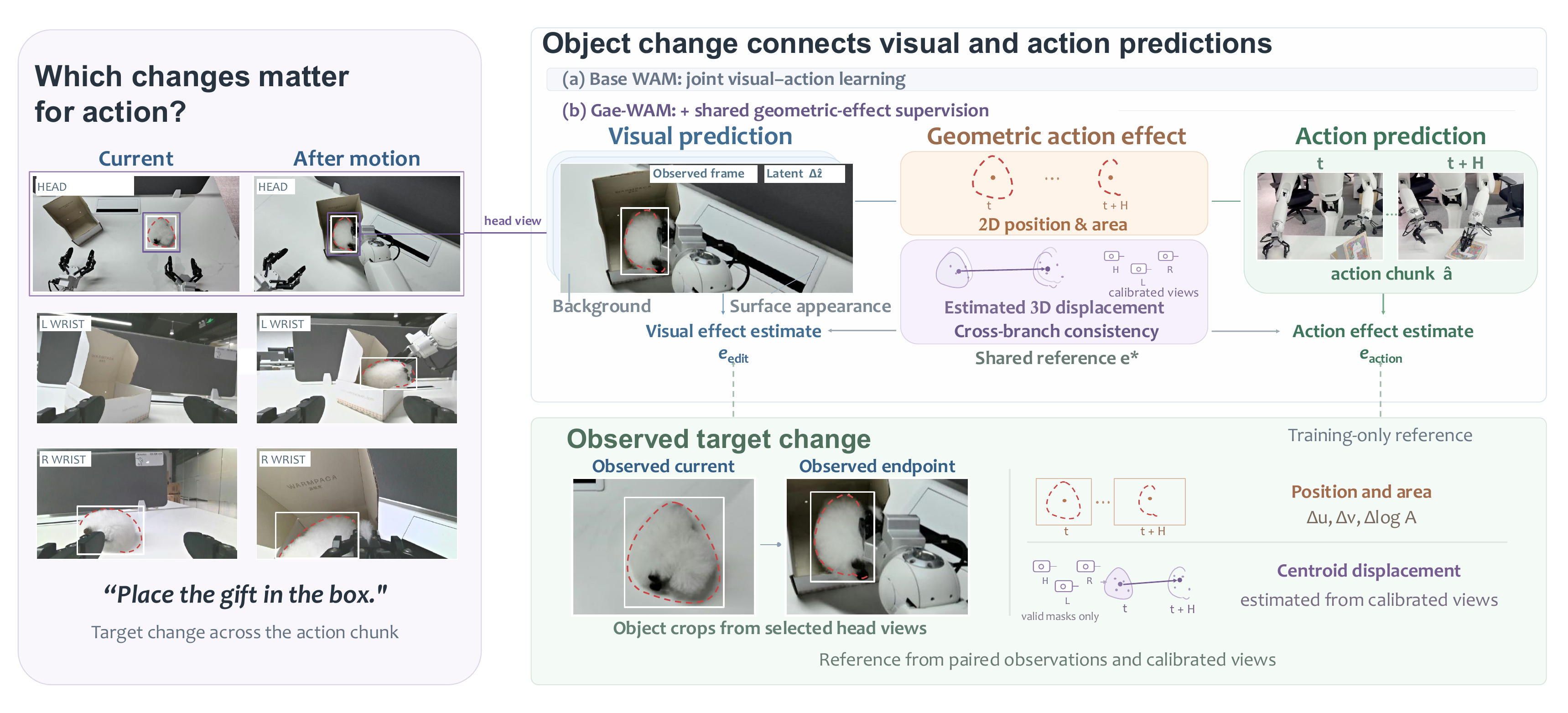}
\captionof{figure}{\textbf{Geometric action effects relate visual and action predictions through the target object.}
The gift is the object acted upon; the box specifies its destination.
(a) Base WAM jointly learns visual and action predictions.
(b) Gae-WAM estimates a shared geometric action effect from each branch. The reference combines changes in the target's projected position and apparent scale relative to each camera with its estimated world-frame displacement. Reference grounding supervises both estimates, while cross-branch consistency aligns them during training.}
\label{fig:overview}
\end{center}

%% file: sections/01_introduction.tex
\section{Introduction}
\label{sec:introduction}

Vision-language-action (VLA) models commonly map visual observations and language instructions to robot actions.
World action models (WAMs) add future visual prediction to action learning.
This additional supervision helps policy representations capture object motion and scene evolution during manipulation.
Fast-WAM uses future-video prediction during training~\citep{yuan2026fastwamworldactionmodels}.
ImageWAM predicts an endpoint observation through image editing and uses intermediate visual representations for action generation~\citep{zhang2026imagewamworldactionmodels}.
Future observations, however, include backgrounds, textures, and lighting variations alongside object motion.
These elements differ in their relevance to action selection.
This raises a question: \emph{How can action prediction emphasize task-relevant information in visual predictions?}

Object-focused prediction targets and motion-based supervision emphasize task-relevant visual changes for action learning~\citep{Zhang_2025_BMVC,yu2026maskwamunifyingmaskprompting,ji2026dcwamdynamiccentricvisualsupervision}.
In a WAM, the predicted endpoint observation and action chunk describe the same manipulation transition in different representation spaces.
A shared description of the target's change provides a basis for relating these predictions.
Action effect modeling offers this perspective through object states and spatial relationships~\citep{ICLR2026_473ac8cf}.
We use changes in target-object geometry between the current and endpoint observations as a shared prediction target.
Both branches are supervised in the same geometric coordinates while retaining their native visual and action outputs.

We introduce \textbf{Gae-WAM}, which connects visual prediction with action learning through a shared geometric action-effect representation (Figure~\ref{fig:overview}).
This representation combines changes in the target's projected position and apparent scale relative to each camera with its estimated displacement in a common world frame.
Target masks and camera calibration provide the corresponding geometric reference from current and endpoint demonstration observations.
Two lightweight, scene-conditioned heads predict this reference from the visual editing difference and the predicted action chunk, respectively.
Reference grounding gives both estimates a common geometric meaning, while cross-branch consistency couples their predictions during joint training.
The geometric losses propagate through the endpoint and action predictions to their respective branches.
All added components are restricted to training, preserving ImageWAM's deployment inputs and action-generation procedure.

Under matched training and evaluation settings, Gae-WAM achieves higher aggregate success than ImageWAM in simulation and on Astribot S1 real-world tasks.
The consistency ablation shows that adding cross-branch consistency improves viewpoint robustness over reference grounding alone.
These results support geometric action effects as a useful training signal for connecting visual prediction with action learning.

Our contributions are as follows:
\begin{itemize}
    \item We formulate geometric action effect modeling as a shared prediction task.
    It connects visual and action predictions through a shared description of camera-relative target projection changes and world-frame object displacement.

    \item We develop Gae-WAM with observation-derived reference grounding and cross-branch consistency.
    These objectives supply object-focused geometric supervision to both prediction branches.
    The method retains the baseline inference procedure.

    \item We evaluate Gae-WAM on simulation benchmarks and Astribot S1, showing improved overall manipulation success.
\end{itemize}

%% file: sections/02_related_work.tex
\section{Related Work}
\label{sec:related_work}

\paragraph{World action models.}
Vision--language--action (VLA) models combine visual--language understanding and action prediction~\citep{pmlr-v229-zitkovich23a,pmlr-v270-kim25c}; diffusion and flow matching generate continuous action sequences~\citep{Chi-RSS-23,BlackK-RSS-25,pmlr-v305-black25a}.
Future visual prediction also supports planning for control~\citep{NEURIPS2023_1d5b9233}.
GR-1 jointly predicts future images and actions after video generative pre-training~\citep{wu2024gr1}, while Seer conditions inverse-dynamics action prediction on forecasted visual states~\citep{tian2025seer}.
Recent WAMs further integrate visual prediction and control through joint generation or auxiliary objectives~\citep{NEURIPS2025_22d4f952,Bi_2026_CVPR,LiL-RSS-26,ICLR2026_748becc4,yuan2026fastwamworldactionmodels}.
ImageWAM jointly learns current-to-endpoint image editing and action prediction over the same action horizon~\citep{zhang2026imagewamworldactionmodels}.
Its paired outputs enable Gae-WAM to relate both predictions through target geometry over the same horizon.

\paragraph{Target-object and motion representations.}
Control-oriented world modeling separates task information from visual distractions~\citep{pmlr-v139-fu21b,pmlr-v162-wang22c}.
Self-supervised dense correspondence localizes object points across observations for visuomotor policy learning~\citep{florence2020correspondence}.
Localization and mask prediction identify manipulated objects~\citep{pmlr-v229-stone23a,Zhang_2025_BMVC,yu2026maskwamunifyingmaskprompting}, while point trajectories and 3D tracking describe their evolution during interaction~\citep{Wen-RSS-24,guan2026point,he20263ddynamicsawaremanipulationendowing,wang2026track4actiondistillingworldcentric3d}.
Moto learns discrete motion tokens from video and transfers motion priors to robot control through joint fine-tuning~\citep{chen2025moto}.
Gae-WAM uses target localization to construct supervision for geometric changes between demonstration endpoints, shared by the visual and action predictions.

\paragraph{Geometry and viewpoint generalization.}
Multi-view geometry relates image projections to spatial coordinates~\citep{Hartley_Zisserman_2004}, and 3D representations provide policy inputs and geometric supervision~\citep{Ze-RSS-24,zhao2026sgwamselfguidedworldmodeling}.
Time-Contrastive Networks learn embeddings from synchronized camera views, encouraging agreement across viewpoints while distinguishing temporally different states~\citep{sermanet2018tcn}.
VISTA uses novel-view synthesis to augment demonstration observations with alternative camera views paired with the original actions~\citep{tian2025vista}.
Gae-WAM retains view-specific projection changes in its supervision and combines them with displacement expressed in a common world frame.

\paragraph{Action effects and visual--action alignment.}
AEM models action outcomes through object-state and spatial-relation cues for procedural mistake detection~\citep{ICLR2026_473ac8cf}.
For robot control, AVDC derives actions from generated videos through dense frame correspondences~\citep{ko2024avdc}.
FLARE aligns diffusion-transformer features with future-observation embeddings, incorporating predictive supervision in latent space~\citep{zheng2025flare}.
Other work connects visual representations with action learning through representation alignment and latent-space modeling~\citep{qiu2026makingforesightactionablerepurposing,wang2026repwamworldactionmodeling}, action-conditioned prediction, future-prior transfer, and auxiliary motion tasks~\citep{pan2026selfwamselfgroundedunifiedworld,bai2026bridgewapredictingworldchanges,li2026fomovlabridgingvisualforesight}.
Imagine2Act derives 3D object transformations from generated goal images for policy conditioning and aligns predicted end-effector motion with object transformations while the object is grasped~\citep{heng2026imagine2actleveragingobjectactionmotion}.
Gae-WAM uses geometry measured from demonstration endpoints as a shared prediction target for visual and action outputs.
Reference grounding assigns both estimates the same geometric meaning, and cross-branch consistency compares their predictions during joint training.

%% file: sections/03_method.tex
\section{Method}
\label{sec:method}

\subsection{Problem Formulation}
\label{sec:problem_formulation}

Given multi-view observations $O_t=\{I_t^{(v)}\}_{v=1}^{V}$,
a language instruction $\ell$, and robot proprioceptive state $q_t$ at time $t$,
the policy predicts an action chunk spanning the next $H$ control steps. Training uses paired transitions
$(O_t,\ell,q_t,\mathbf a^*,O_{t+H}^*)$, where $\mathbf a^*=\mathbf a^*_{t:t+H-1}\in\mathbb R^{H\times d_a}$ is the demonstrated action chunk
and $O_{t+H}^*$ its endpoint observation.
ImageWAM jointly predicts actions and endpoint visual states~\citep{zhang2026imagewamworldactionmodels}.

Task semantics specify the target object or object set; each action chunk determines the current and endpoint observations used to measure its change.
A \emph{geometric action effect} combines camera-relative target projection changes with world-frame target displacement over an action chunk.
Current--endpoint demonstration observations provide a reference $e^*$ for two auxiliary estimates: $e_{\mathrm{edit}}$ from the visual prediction and $e_{\mathrm{action}}$ from the action prediction.
Grounding both estimates in the observed change and enforcing their consistency introduces target-object geometry into joint visual--action training.

\begin{figure*}[t]
\centering
\includegraphics[width=0.98\textwidth]{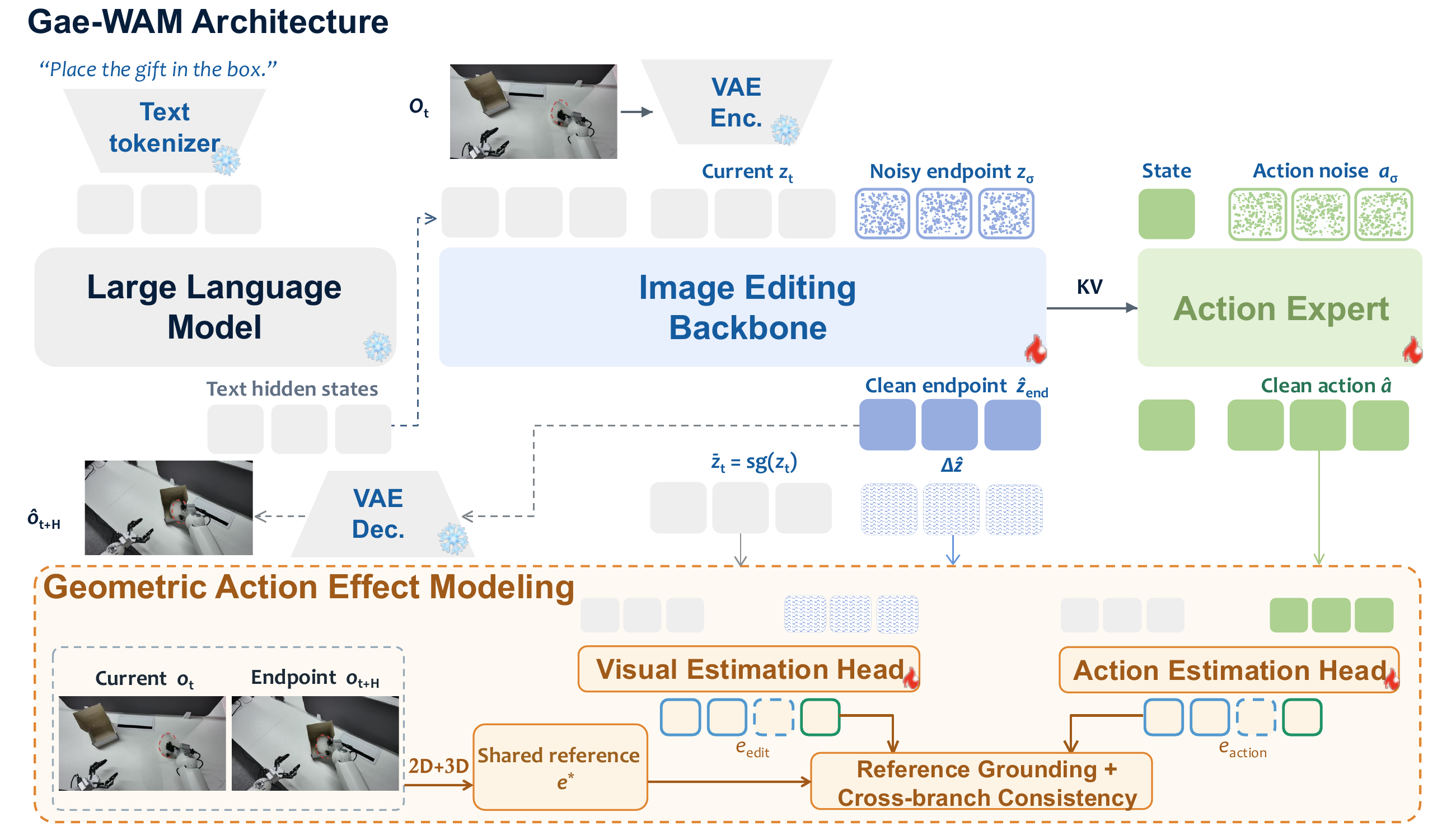}
\caption{\textbf{Gae-WAM architecture.} Two auxiliary heads estimate geometric action effects from predicted editing differences and action chunks, conditioned on the current scene.
Current--endpoint observations provide a shared reference $e^*$ comprising camera-relative projection changes and world-frame target displacement for grounding both effect estimates; cross-branch consistency aligns them.
Reference construction and both auxiliary heads are used during training.}
\label{fig:architecture}
\end{figure*}

\subsection{Geometric Action Effect Reference}
\label{sec:effect_representation}

Target masks identify the task-specified object or object set in each view.
Together with the corresponding camera calibration, they provide the annotations used to construct the geometric reference.
The selected target is shared across views, while its projected position and scale are measured in each view.
These annotations can be prepared offline and reused across training windows and runs.
Supplementary Sec.~\ref{supp:teacher} details target selection, mask acquisition, and reference construction for each setting.
The reference concatenates camera-relative 2D projection changes across views and 3D target displacement in a common world frame:
\begin{equation}
e^*=
\left[
(e_{\mathrm{2D}}^{*,(1)})^\top,\ldots,
(e_{\mathrm{2D}}^{*,(V_{\max})})^\top,
(e_{\mathrm{3D}}^*)^\top
\right]^\top,
\end{equation}
where $V_{\max}$ is the maximum number of camera views and $D_e=3V_{\max}+3$.
Each view contributes centroid and area changes; the final three coordinates describe workspace displacement.
The target dimension is independent of image resolution and action dimension.

\paragraph{Camera-relative 2D changes.}
Let $M_t^{(v)}$ and $M_{t+H}^{(v)}$ be the target's current and endpoint masks in view $v$.
The per-view component is
\begin{equation}
e_{\mathrm{2D}}^{*,(v)}
=
[\Delta\bar u^{(v)},\Delta\bar v^{(v)},\delta_A^{(v)}]^\top,
\end{equation}
where $\Delta\bar u^{(v)}$ and $\Delta\bar v^{(v)}$ are the endpoint-minus-current differences in normalized mask-centroid coordinates.
Let $A_\tau^{(v)}$ denote the target mask's image area fraction at time $\tau$.
The area component $\delta_A^{(v)}$ is $\log[(A_{t+H}^{(v)}+\varepsilon)/(A_t^{(v)}+\varepsilon)]$ truncated to $[-2,2]$, where $\varepsilon$ ensures numerical stability.
The centroid terms encode image-plane motion, while the log-area ratio captures relative changes in apparent size from the same camera view.

\paragraph{3D spatial reference.}
Using camera intrinsics and extrinsics $K_\tau^{(v)},T_\tau^{(v)}$ and multi-view target masks,
we construct sparse visual hulls~\citep{laurentini1994visualhull} at $\tau\in\{t,t+H\}$.
At each endpoint, we sample candidate 3D points along rays through the target region and retain those supported by the target silhouettes in other valid views.
A confidence-weighted average of the surviving points gives the target centroid.
Using the corresponding camera poses expresses both endpoint estimates, $c_t$ and $c_{t+H}$, in a common world frame.
The world-coordinate component is
\begin{equation}
e_{\mathrm{3D}}^*
=
S_p^{-1}(c_{t+H}-c_t),
\end{equation}
where $S_p\in\mathbb R^{3\times3}$ is a predefined matrix normalizing world-coordinate displacement components.
A spatial displacement can produce different projection changes across cameras, and camera motion can also change those projections.
The per-view terms retain these camera--object relationships, while the common-frame displacement describes the target's movement through the workspace.

Reference construction also outputs per-dimension validity $\nu^*\in\{0,1\}^{D_e}$ and confidence
$\kappa^*\in[0,1]^{D_e}$ to weight supervision.
Missing views and invalid 3D estimates receive zero weight.
Each 2D component requires valid target masks at both endpoints, with paired confidence given by the smaller endpoint confidence.
3D supervision requires valid reconstructions at both endpoints.
Each valid geometric dimension contributes individually to the weighted objective.

\subsection{Geometric Action Effect Modeling}
\label{sec:architecture}

Gae-WAM retains ImageWAM's image-editing backbone and action expert,
adding two lightweight auxiliary heads for geometric action effect modeling (Figure~\ref{fig:architecture}).

\paragraph{Image editing and action generation.}
A frozen VAE encodes multi-view RGB observations concatenated in fixed order into $z_t$.
Language, proprioception, and current image tokens form the conditioning prefix. The action expert reads intermediate key--value representations from the editing branch, as in ImageWAM.
From noisy endpoint latents $z_{\sigma_z}$ and actions $\mathbf a_{\sigma_a}$,
the branches predict respective flow velocities $\hat v_{\mathrm{img}}$ and $\hat v_{\mathrm{act}}$,
yielding one-step clean estimates during flow-matching training:
\begin{equation}
\hat z_{\mathrm{end}}
=z_{\sigma_z}-\sigma_z\hat v_{\mathrm{img}},
\qquad
\hat{\mathbf a}
=\mathbf a_{\sigma_a}-\sigma_a\hat v_{\mathrm{act}}.
\end{equation}

\paragraph{Two geometric estimates.}
With stop-gradient operator $\operatorname{sg}(\cdot)$, define $\bar z_t=\operatorname{sg}(z_t)$
and predicted editing difference $\Delta\hat z=\hat z_{\mathrm{end}}-\bar z_t$.
The heads compute
\begin{equation}
    \begin{aligned}
        e_{\mathrm{edit}}
        &=H_{\mathrm{edit}}(\bar z_t,\Delta\hat z),\\
        e_{\mathrm{action}}
        &=H_{\mathrm{action}}(\bar z_t,\hat{\mathbf a}),
    \end{aligned}
    \label{eq:effect_predictions}
\end{equation}
where $e_{\mathrm{edit}},e_{\mathrm{action}}\in\mathbb R^{D_e}$ are scene-conditioned geometric estimates from the two prediction paths.
Both heads estimate the demonstration-derived geometric change, conditioned on the current visual latent and their respective branch's prediction.
Independent attention-pooling and multilayer-perceptron parameters accommodate the different input representations while mapping both to the same geometric effect space.
The direct current-latent input to each head is detached; gradients through the predicted endpoint and action chunk propagate geometric supervision to the backbone. Supplementary Sec.~\ref{supp:libero_heads} details the heads.

The current scene provides spatial context for interpreting each branch's prediction.
A control sequence can produce different target changes from different initial configurations, while an editing difference describes visual change relative to its starting observation.

\begingroup
\newsavebox{\GaeAttentionPanel}
\newsavebox{\GaeRealPanel}
\newsavebox{\GaeCombinedPanel}
\newlength{\GaePanelHeight}
\newlength{\GaeLabelMargin}

\begin{figure*}[t]
\centering
\def\GaeAttentionAsset{figures/GaeWAM_attention_horizontal.pdf}
\def\GaeRealAsset{figures/astribot_s1_real_setup.pdf}

\sbox{\GaeAttentionPanel}{\includegraphics[height=1cm]{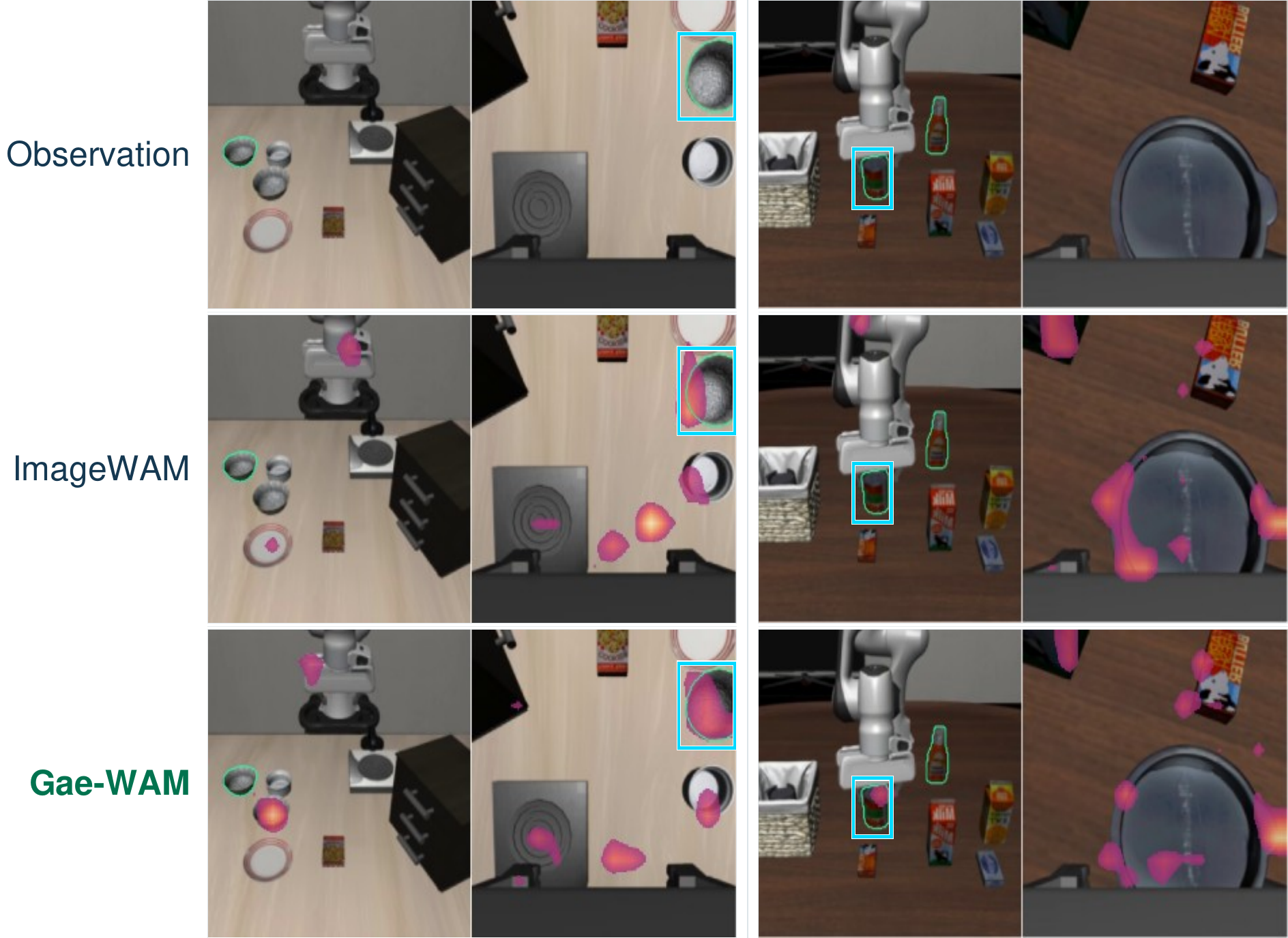}}
\sbox{\GaeRealPanel}{\includegraphics[height=1cm]{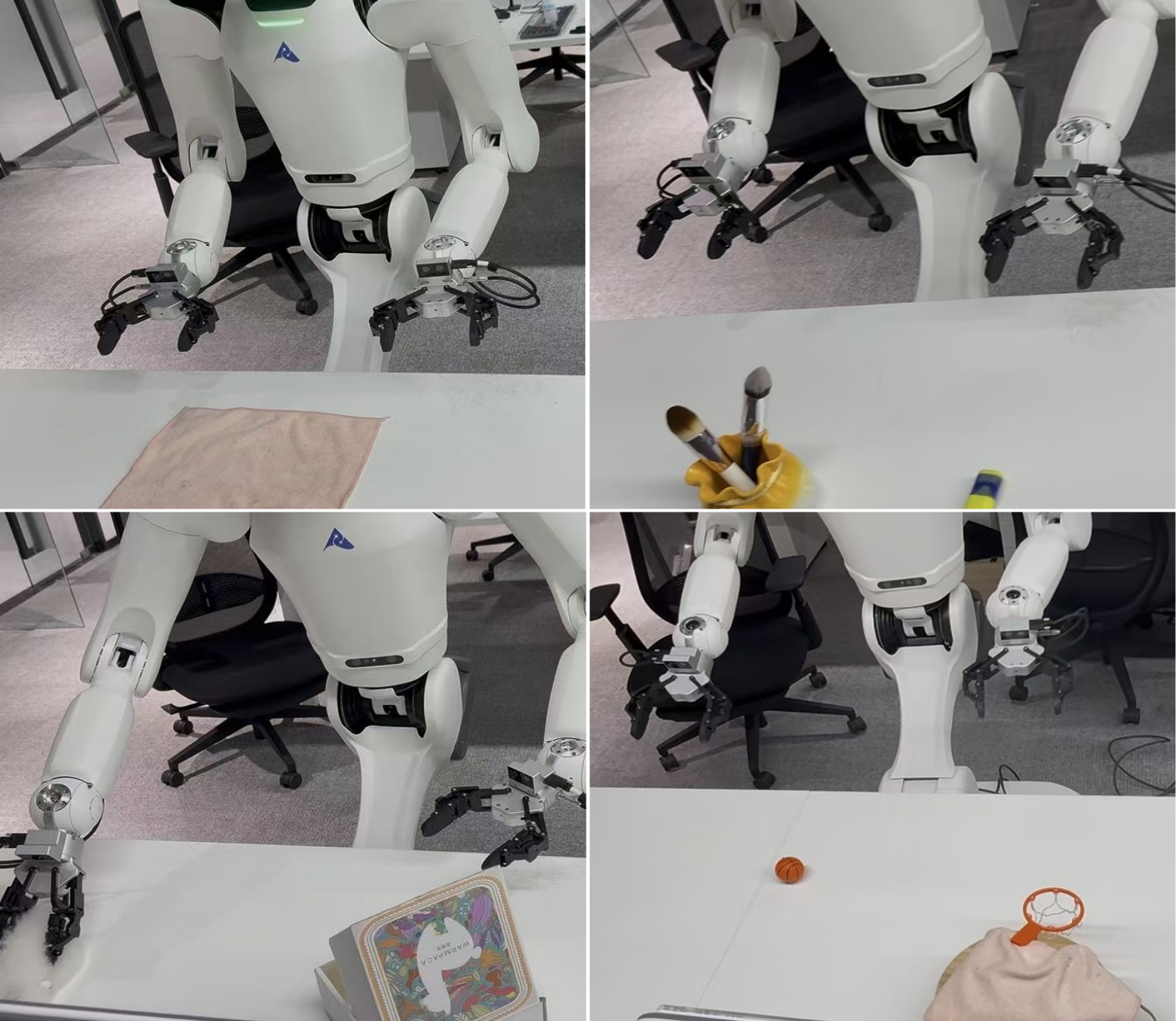}}
\sbox{\GaeCombinedPanel}{%
  \resizebox{0.97\linewidth}{!}{%
    \usebox{\GaeAttentionPanel}\usebox{\GaeRealPanel}%
  }%
}
\setlength{\GaePanelHeight}{%
  \dimexpr\ht\GaeCombinedPanel+\dp\GaeCombinedPanel\relax}
\sbox{\GaeAttentionPanel}{%
  \includegraphics[height=\GaePanelHeight]{\GaeAttentionAsset}}
\sbox{\GaeRealPanel}{%
  \includegraphics[height=\GaePanelHeight]{\GaeRealAsset}}
\setlength{\GaeLabelMargin}{%
  \dimexpr\wd\GaeAttentionPanel-\wd\GaeRealPanel\relax}

\captionsetup[subfigure]{font=small,skip=3pt,
  justification=centering,singlelinecheck=true}
\begin{subfigure}[t]{\wd\GaeAttentionPanel}
\vspace{0pt}
\centering
\usebox{\GaeAttentionPanel}
\captionsetup{margin={\GaeLabelMargin,0pt}}
\caption{Target-region attention on LIBERO.}
\label{fig:attention_compact}
\end{subfigure}\hfill%
\begin{subfigure}[t]{\wd\GaeRealPanel}
\vspace{0pt}
\centering
\usebox{\GaeRealPanel}
\caption{Astribot S1 real-world tasks.}
\label{fig:real_setup}
\end{subfigure}

\captionsetup{skip=5pt}
\caption{\textbf{Attention comparison and real-world tasks.}
(a) ImageWAM and Gae-WAM share the color scale and Q95 threshold.
Cyan boxes mark target regions; green contours show target masks.
(b) Towel folding, pen storage, gift packing, and basketball placement, in reading order.}
\label{fig:real_attention}
\end{figure*}
\endgroup

\subsection{Grounding and Cross-Branch Consistency}
\label{sec:training}

\paragraph{Base WAM objective.}
ImageWAM's flow-matching objective uses ground-truth target $x_0$:
\begin{equation}
x_\sigma=(1-\sigma)x_0+\sigma\epsilon,
\qquad
v^*=\epsilon-x_0,
\end{equation}
where $\epsilon$ is sampled noise and $\sigma$ the noise level.
The visual and action targets $x_0$ are the ground-truth endpoint latent and demonstrated action chunk, respectively.
Their respective flow-matching losses give
$\mathcal L_{\mathrm{WAM}}=\lambda_{\mathrm{img}}\mathcal L_{\mathrm{img}}+\lambda_{\mathrm{act}}\mathcal L_{\mathrm{act}}$.
\paragraph{Geometric action effect supervision.}
To account for reference reliability and prediction noise, we use
per-dimension weights
$\omega_{n,d}=\chi_n\nu^*_{n,d}\kappa^*_{n,d}$
for sample $n$ and reference dimension $d$.
Here, $\chi_n$ selects valid, unpadded action windows whose image and action noise levels lie in the admissible band.
These weights define a confidence-weighted distance using the
Smooth-$L_1$ loss $\rho_\beta$ with parameter $\beta$:
\begin{equation}
D_\omega(x,y)
=
\frac{
\sum_{n,d}\omega_{n,d}\rho_\beta(x_{n,d}-y_{n,d})
}{
\sum_{n,d}\omega_{n,d}+\varepsilon
}.
\end{equation}

The loss combines confidence-weighted errors over the valid components of the geometric reference.
Per-view projection changes are supervised wherever the endpoint masks are valid, while 3D displacement requires valid reconstructions at both endpoints.

Reference grounding anchors both estimates to the observed geometric change.
Cross-branch consistency additionally penalizes differences between their predictions for the same transition.
Estimates with similar reference error can disagree in direction or across geometric components; the consistency term directly constrains their mutual agreement during joint training.
We implement consistency with symmetric stop-gradient terms, passing gradients through one effect estimate at a time while treating the other as a fixed target:
\begin{equation}
\begin{aligned}
\mathcal L_{\mathrm{ground}} &=
\lambda_e D_\omega(e_{\mathrm{edit}},e^*)
+\lambda_a D_\omega(e_{\mathrm{action}},e^*),\\
\mathcal L_{\mathrm{cons}} &=
\tfrac12 D_\omega\!\bigl(e_{\mathrm{edit}},\operatorname{sg}(e_{\mathrm{action}})\bigr)\\
&\quad +\tfrac12 D_\omega\!\bigl(\operatorname{sg}(e_{\mathrm{edit}}),e_{\mathrm{action}}\bigr).
\end{aligned}
\end{equation}

We incorporate the geometric losses with an overall weight
$\lambda_E$ and a relative consistency weight $\lambda_c$.
Their contribution is introduced gradually through $\alpha(k)$,
which increases linearly over the initial training steps $k$:
\begin{equation}
\mathcal{L}
=
\mathcal{L}_{\mathrm{WAM}}
+
\lambda_E\alpha(k)
\left(
\mathcal{L}_{\mathrm{ground}}
+
\lambda_c\mathcal{L}_{\mathrm{cons}}
\right).
\end{equation}

\subsection{Inference}
\label{sec:inference}

Gae-WAM retains ImageWAM's action generation procedure, conditioned on current multi-view observations, language, and proprioception:
\begin{equation}
\hat{\mathbf a}_{t:t+H-1}
=
\pi_\theta(O_t,\ell,q_t;\epsilon_a),
\end{equation}
where $\epsilon_a$ is initial action-sampling noise.
Masks, camera parameters, visual hull and reference construction, and auxiliary heads serve training only.

%% file: sections/04_experiments.tex
\section{Experiments}
\label{sec:experiments}

We evaluate Gae-WAM on three simulation benchmarks and Astribot S1 real-world tasks.

\newsavebox{\GaeBenchmarkMeasure}
\newcommand{\GaeBenchmarkTable}[3]{%
  \setlength{\tabcolsep}{0pt}%
  \sbox{\GaeBenchmarkMeasure}{\begin{tabular}{@{}#1@{}}#3\end{tabular}}%
  \setlength{\tabcolsep}{\dimexpr(\linewidth-\wd\GaeBenchmarkMeasure)/#2\relax}%
  \begin{tabular}{@{}#1@{}}#3\end{tabular}%
}

\begin{table*}[t]
\centering
\begin{minipage}[t]{0.59\linewidth}
\vspace{0pt}
\centering
\captionsetup{font=normalsize}
\caption{\textbf{LIBERO success rates (\%).}}
\label{tab:libero}
\small
\renewcommand{\arraystretch}{1.0}
\GaeBenchmarkTable{>{\columncolor{white}[0pt][\tabcolsep]}lrrrr>{\columncolor{white}[\tabcolsep][0pt]}r}{10}{%
\toprule
Method & \multicolumn{1}{c}{Spatial} & \multicolumn{1}{c}{Object} & \multicolumn{1}{c}{Goal} & \multicolumn{1}{c}{Long} & \multicolumn{1}{c@{}}{Avg.}\\
\midrule
$\pi_{0.5}$~\citep{pmlr-v305-black25a} & 98.80 & 98.20 & \textbf{98.00} & 92.40 & 96.90\\
Motus~\citep{Bi_2026_CVPR} & 96.80 & 99.80 & 96.60 & 97.60 & 97.70\\
LingBot-VA~\citep{LiL-RSS-26} & 98.50 & 99.60 & 97.20 & \textbf{98.50} & \textbf{98.50}\\
\midrule
RynnVLA-002~\citep{cen2026rynnvla002unifiedvisionlanguageactionworld} & \textbf{99.00} & 99.80 & 96.40 & 94.40 & 97.40\\
Fast-WAM~\citep{yuan2026fastwamworldactionmodels} & 98.20 & \textbf{100.00} & 97.00 & 95.20 & 97.60\\
\addlinespace[2pt]
ImageWAM$^\dagger$ & 97.42 & 99.73 & 97.51 & 94.98 & 97.41\\
\rowcolor{oursrow}
\textbf{Gae-WAM} & 98.18 & 99.69 & \textbf{98.00} & 94.76 & 97.66\\
\bottomrule
}
\end{minipage}\hfill
\begin{minipage}[t]{0.38\linewidth}
\vspace{0pt}
\centering
\captionsetup{font=normalsize}
\caption{\textbf{RoboTwin2.0 C2R (\%).}}
\label{tab:robotwin}
\small
\renewcommand{\arraystretch}{1.0}
\GaeBenchmarkTable{>{\columncolor{white}[0pt][\tabcolsep]}lrr>{\columncolor{white}[\tabcolsep][0pt]}r}{6}{%
\toprule
Method & \multicolumn{1}{c}{Clean} & \multicolumn{1}{c}{Rand.} & \multicolumn{1}{c@{}}{Avg.}\\
\midrule
GR00T-N1.7~\citep{groot17modelcard} & 43.60 & 20.70 & 32.15\\
$\pi_{0.5}$~\citep{pmlr-v305-black25a} & 73.10 & \textbf{47.90} & \textbf{60.50}\\
\midrule
StarVLA~\citep{community2026starvlalegolikecodebasevisionlanguageaction} & 58.10 & 10.60 & 34.35\\
AHA-WAM~\citep{cai2026ahawamasynchronoushorizonadaptiveworldactionmodeling} & 64.30 & 3.20 & 33.80\\
Fast-WAM~\citep{yuan2026fastwamworldactionmodels} & 77.80 & 1.90 & 39.90\\
\addlinespace[2pt]
ImageWAM$^\dagger$ & 80.20 & 13.32 & 46.76\\
\rowcolor{oursrow}
\textbf{Gae-WAM} & \textbf{81.44} & 13.02 & 47.23\\
\bottomrule
}
\end{minipage}

\vspace{3pt}
\begin{minipage}{\linewidth}
\small
Methods above the separator use additional robot-policy pretraining; those below do not.
$\dagger$: trained under our comparison settings. Our LIBERO results average three training seeds, with three evaluations each. Bold: column maximum.
RoboTwin2.0 Avg. weights Clean and Randomized equally.
Sources: Supplementary Sec.~\ref{supp:baseline_sources}.
\end{minipage}
\par\vspace{6pt}
\centering
\captionsetup{font=normalsize}
\small
\caption{\textbf{LIBERO-Plus success rates (\%).}
$\dagger$: trained under our comparison settings. P.T.: additional robot-policy pretraining. Bold: column maximum.
ImageWAM and Gae-WAM results average three training seeds, with three evaluations each. Avg. pools instances. Baseline sources: Supplementary Sec.~\ref{supp:baseline_sources}.}
\label{tab:liberoplus}
\setlength{\tabcolsep}{1.5pt}
\GaeBenchmarkTable{>{\columncolor{white}[0pt][\tabcolsep]}lcccccccc>{\columncolor{white}[\tabcolsep][0pt]}c}{18}{
\toprule
Method & P.T. & Cam. & Robot & Lang. & Light
& Bg. & Noise & Layout & Avg.\\
\midrule
OpenVLA-OFT~\citep{Fei_2026_CVPR}
& $\checkmark$ & 56.40 & 31.90 & 79.50 & 88.70
& 93.30 & 75.80 & 74.20 & 69.60\\

$\pi_0$-FAST~\citep{Fei_2026_CVPR}
& $\checkmark$ & 65.10 & 21.60 & 61.00 & 73.20
& 73.20 & 74.40 & 68.80 & 61.60\\

SG-WAM~\citep{zhao2026sgwamselfguidedworldmodeling}
& $\times$ & 58.60 & 48.90 & 81.40 & 89.80
& 86.10 & 80.70 & 74.20 & 73.00\\

Cosmos Policy~\citep{zhang2026worldactionmodelsgeneralize}
& $\times$ & 75.80 & 63.30 & 81.70 & 96.50
& 88.90 & 92.70 & 82.20 & 82.20\\

$\pi_{0.5}$~\citep{zhang2026worldactionmodelsgeneralize}
& $\checkmark$ & 75.40 & \textbf{77.50} & 85.60 & \textbf{96.90}
& \textbf{94.60} & 89.70 & \textbf{85.70} & \textbf{85.70}\\
\midrule
ImageWAM$^\dagger$
& $\times$ & 76.66 & 47.53 & 90.23 & 95.86
& 86.33 & 94.75 & 79.88 & 80.84\\

\rowcolor{oursrow}
\textbf{Gae-WAM}
& $\times$ & \textbf{79.20} & 49.20 & \textbf{90.35} & 95.99
& 86.84 & \textbf{95.16} & 80.58 & 81.76\\
\bottomrule
}
\end{table*}

\begin{table}[t]
\centering
\caption{\textbf{Astribot S1 task success (\%).} 30 trials per task and method. Pooled successes: ImageWAM 62/120; Gae-WAM 68/120. $\Delta$: percentage points.}
\label{tab:real}
\small
\setlength{\tabcolsep}{2.8pt}
\begin{tabular}{lrrr}
\toprule
Task & ImageWAM & Gae-WAM & $\Delta$\\
\midrule
Fold Towel & 50.00 & 43.33 & $-6.67$\\
Pen Storage & 50.00 & 53.33 & $+3.33$\\
Pack Gift & 46.67 & 56.67 & $+10.00$\\
Basketball Placement & 60.00 & 73.33 & $+13.33$\\
\midrule
\rowcolor{oursrow}\textbf{Overall} & 51.67 & 56.67 & $+5.00$\\
\bottomrule
\end{tabular}
\end{table}

\subsection{Experimental Setup}

\paragraph{Benchmarks and evaluation.}
LIBERO comprises Spatial, Object, Goal, and Long~\citep{NEURIPS2023_8c3c6668}, with 1,000 rollouts per evaluation seed (250 per suite).
LIBERO-Plus provides 10,030 instances across seven perturbation axes: camera viewpoint, robot initial state, language, lighting, background texture, sensor noise, and object layout~\citep{Fei_2026_CVPR}.
Each LIBERO-Plus instance is evaluated once per evaluation seed. The ImageWAM and Gae-WAM results in Tables~\ref{tab:libero} and~\ref{tab:liberoplus}, and all variants in Table~\ref{tab:ga}, average three independent training seeds (42--44), each evaluated with seeds 42--44. Each checkpoint's success rate pools its three evaluations. Table~\ref{tab:representation} compares shared targets using one training seed and the same evaluation seeds. Supplementary Sec.~\ref{supp:multiseed} provides the individual results.
On RoboTwin2.0, we follow the Clean-to-Randomized (C2R) protocol~\citep{chen2026robotwin}, training from the shared base initialization on clean demonstrations and evaluating bimanual manipulation in Clean (Easy) and Randomized (Hard) scenes.
Real-world evaluation uses Astribot S1 for towel folding, pen storage, gift packing, and basketball placement (Figure~\ref{fig:real_attention}\subref{fig:real_setup}).

\paragraph{Comparison settings.}
Within each benchmark, ImageWAM and Gae-WAM share demonstrations, base initialization, training budget, deployment inputs, and action-execution settings.
We use 16-step action chunks, with geometric references constructed from the corresponding current--endpoint demonstration observations.
Real-world comparisons match initial conditions, success criteria, and time limits.
Image, video, and vision--language pretraining are part of model initialization.
Our matched runs use no additional robot-policy pretraining.
Supplementary Secs.~\ref{supp:impl}, \ref{supp:baseline_sources}, and~\ref{supp:robotwin} detail baseline pretraining, training settings, and evaluation protocols.

\begin{figure*}[t]
\centering
\includegraphics[width=\linewidth,keepaspectratio]{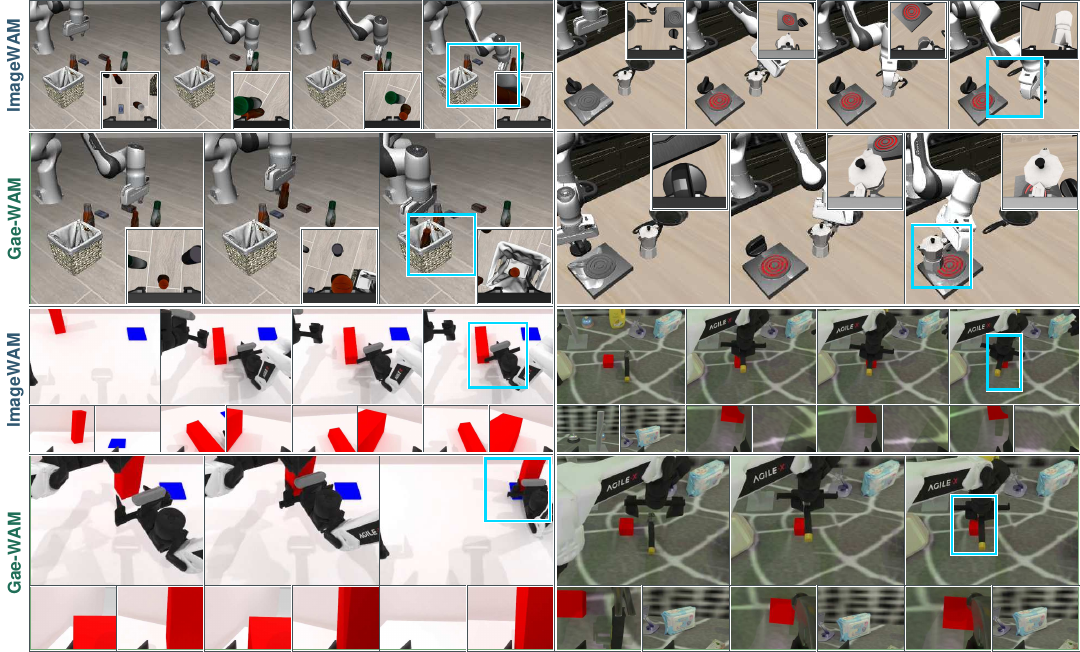}
\caption{\textbf{Closed-loop manipulation under perturbations.}
Matched ImageWAM/Gae-WAM keyframes show contact, object manipulation, and final states in task-progress order. Cyan boxes mark gripper--object interactions and final object configurations.}
\label{fig:rollouts}
\end{figure*}

\subsection{Main Results}

\label{sec:main_results}

\paragraph{LIBERO and LIBERO-Plus.}
Gae-WAM reaches $97.66\%$ success on standard LIBERO, compared with $97.41\%$ for ImageWAM (Table~\ref{tab:libero}).
Spatial success increases from $97.42\%$ to $98.18\%$, and Goal success from $97.51\%$ to $98.00\%$.

On LIBERO-Plus, success increases from $80.84\%$ to $81.76\%$ (Table~\ref{tab:liberoplus}).
Under camera-viewpoint perturbations, success increases from $76.66\%$ to $79.20\%$.
Robot-initial-state and object-layout success increase by $1.67$ and $0.70$ percentage points, respectively.
These improvements span changes in visual projection as well as robot initialization and object arrangement.

\paragraph{RoboTwin2.0.}
With clean-only downstream training, Gae-WAM achieves $81.44\%$ success on Clean scenes (Table~\ref{tab:robotwin}).
Randomized success changes from $13.32\%$ to $13.02\%$, while the equally weighted average increases from $46.76\%$ to $47.23\%$.

\paragraph{Astribot S1 real-world experiments.}

\label{sec:real_results}

\label{sec:real_attention}

Gae-WAM improves overall Astribot S1 success from ImageWAM's $51.67\%$ to $56.67\%$ (Table~\ref{tab:real}).
Success improves on basketball placement, gift packing, and pen storage.

\begin{table*}[t]
\centering
\captionsetup{font=normalsize}
\caption{\textbf{Shared-target ablation on LIBERO-Plus (\%).}
One training seed, with three evaluation seeds per checkpoint. Bold: column maximum.}
\label{tab:representation}
\small
\setlength{\tabcolsep}{3pt}
\renewcommand{\arraystretch}{1.08}
\GaeBenchmarkTable{>{\columncolor{white}[0pt][\tabcolsep]}lccccccc>{\columncolor{white}[\tabcolsep][0pt]}c}{16}{
\toprule
Variant
& Cam. & Robot & Lang. & Light
& Bg. & Noise & Layout & Avg. \\
\midrule
ImageWAM
& 74.94 & 45.25 & 90.13 & 96.64
& 86.40 & 95.23 & 79.48 & 80.31 \\

FullAlign
& 73.98 & 46.97 & \textbf{93.30} & \textbf{97.75}
& 87.55 & 94.34 & 78.45 & 80.86 \\

Gae-WAM (2D-only)
& 74.63 & 47.66 & 90.44 & 95.68
& \textbf{88.04} & 95.02 & 79.50 & 80.71 \\

\rowcolor{oursrow}
\textbf{Gae-WAM}
& \textbf{78.82} & \textbf{48.47} & 88.01 & 96.06
& 85.75 & \textbf{95.36} & \textbf{80.79} & \textbf{81.18} \\
\bottomrule
}

\par\vspace{6pt}
\centering
\captionsetup{font=normalsize}
\small
\caption{\textbf{Training-objective ablation on LIBERO-Plus (\%).}
Three training seeds, with three evaluation seeds per checkpoint.
Ground.: shared geometric-reference supervision; Cons.: cross-branch consistency. Bold: column maximum.}
\label{tab:ga}
\setlength{\tabcolsep}{2.5pt}
\GaeBenchmarkTable{>{\columncolor{white}[0pt][\tabcolsep]}lccccccccc>{\columncolor{white}[\tabcolsep][0pt]}c}{20}{
\toprule
Method & Ground. & Cons. & Cam. & Robot & Lang. & Light & Bg. & Noise & Layout & Avg.\\
\midrule
ImageWAM & $\times$ & $\times$ & 76.66 & 47.53 & 90.23 & 95.86 & 86.33 & 94.75 & 79.88 & 80.84\\
DirectAlign & $\times$ & $\checkmark$ & 75.37 & 46.37 & 88.67 & 94.00 & 81.98 & 90.85 & 78.11 & 78.65\\
Grounding-only
& $\checkmark$ & $\times$
& 76.90 & 48.90 & 89.42 & \textbf{96.21}
& 86.53 & 94.26 & 80.18 & 80.99 \\
\rowcolor{oursrow}
\textbf{Gae-WAM} & $\checkmark$ & $\checkmark$ & \textbf{79.20} & \textbf{49.20} & \textbf{90.35} & 95.99 & \textbf{86.84} & \textbf{95.16} & \textbf{80.58} & \textbf{81.76}\\
\bottomrule
}
\end{table*}

\subsection{Analysis}

\label{sec:analysis}

\paragraph{Success by task type.}
We group RoboTwin2.0 tasks by operation, pooling Clean and Randomized trials ($200$ per task and method; Supplementary Sec.~\ref{supp:robotwin_types}).
Transport, placement, and storage contribute 55 additional successes.
These operations involve moving a target through the workspace, making its displacement directly relevant to the task outcome.
Success also improves for stacking, sorting, bimanual handovers, and trash dumping.
Success decreases for articulated-object manipulation and tasks involving tool use or alignment.

\paragraph{Visual emphasis and closed-loop behavior.}
\label{sec:attention_analysis}
\label{sec:qualitative}
Figure~\ref{fig:real_attention}\subref{fig:attention_compact} compares target-region attention for ImageWAM and Gae-WAM on identical selected LIBERO inputs.
The maps share layers, head aggregation, color scales, and display thresholds.
Target-region measurements show greater attention in several selected states, with similar allocation at contact onset (Supplementary Sec.~\ref{supp:attention}).
Figure~\ref{fig:rollouts} shows matched closed-loop gripper--object interactions and final configurations through contact, transport, and placement.

We examine the policy's response to viewpoint changes by varying the external camera while holding the physical state and other policy inputs fixed.
Gae-WAM's translation and rotation commands change less on average than those of ImageWAM under these interventions (Supplementary Sec.~\ref{supp:consistency}).
The fixed-state comparison complements closed-loop success by examining the policy's immediate motion response to an alternative view of the same scene.

\subsection{Ablation Studies}

\label{sec:ablations}

We examine the choice of shared prediction target, the contribution of 3D displacement, and the roles of reference grounding and cross-branch consistency.
All variants use ImageWAM's base model and training settings.

\paragraph{Q1: How does target geometry compare with scene-level future-state alignment?}
All variants retain ImageWAM's endpoint-image and action objectives.
Table~\ref{tab:representation} compares their additional shared prediction targets.
FullAlign uses the ground-truth endpoint's VAE latent, spatially pooled to retain the layout of the entire scene.
The visual branch pools its predicted endpoint latent, and an action-conditioned predictor estimates the same representation from the current scene and predicted actions.
Both receive reference grounding and cross-branch consistency.
Gae-WAM uses camera-relative target projection changes and world-frame displacement as its shared target (Supplementary Sec.~\ref{supp:variant_definitions}).

Gae-WAM achieves $81.18\%$ overall success versus $80.86\%$ for FullAlign.
Camera-viewpoint success improves by $4.84$ percentage points and object-layout success by $2.34$.

\paragraph{Q2: What does 3D displacement add beyond per-view 2D changes?}
The 2D-only variant retains reference grounding and cross-branch consistency, using camera-relative target projection changes measured by per-view centroid and projected-area differences.
Adding estimated 3D displacement improves overall success on both LIBERO-Plus and standard LIBERO (Table~\ref{tab:representation}; Supplementary Sec.~\ref{supp:perseed}).
Under camera-viewpoint changes, success increases from $74.63\%$ to $78.82\%$.
Robot-initial-state and object-layout success also improve.
The 2D terms describe view-specific camera--object relationships, while 3D displacement provides a shared spatial reference.
The trajectory in Supplementary Sec.~\ref{supp:stage_geometry} illustrates this complementarity: wrist-view changes characterize approach, while workspace displacement describes transport with a relatively stable wrist projection.

\paragraph{Q3: Does cross-branch consistency help beyond reference grounding?}
\label{sec:grounding_consistency}
Grounding-only retains both heads and their geometric-reference supervision while removing cross-branch consistency.
DirectAlign applies consistency to freely learned representations (Table~\ref{tab:ga}).

DirectAlign achieves $78.65\%$ overall success, compared with $80.84\%$ for ImageWAM.
Grounding-only achieves $80.99\%$.
Adding cross-branch consistency increases success to $81.76\%$, with camera-viewpoint success rising from $76.90\%$ to $79.20\%$.
These results support cross-branch consistency as an additional training signal beyond independent reference grounding.

\subsection{Limitations}
\label{sec:limitations}
The reference supervises projected centroid and area changes and 3D translation, without explicitly supervising rotation, deformation, contact, or object relations.
Reference accuracy also depends on target segmentation, camera calibration, visibility, and visual-hull discretization.
Supplementary Sec.~\ref{supp:representation_scope} discusses these limitations and extensions.

%% file: sections/05_conclusion.tex
\section{Conclusion}
\label{sec:conclusion}

Gae-WAM connects visual and action predictions through camera-relative projection changes and world-frame target displacement.
Two scene-conditioned heads map the predicted visual change and action chunk into this shared geometric space.
Reference grounding and cross-branch consistency provide supervision during training while preserving ImageWAM's deployment inputs and action-generation procedure.
Experiments show higher aggregate success than ImageWAM on simulation benchmarks and Astribot S1 tasks, with improved robustness to camera-viewpoint changes on LIBERO-Plus.
Ablations examine the shared target, 3D displacement, and cross-branch consistency, highlighting target geometry as supervision for joint visual--action learning.

%% file: sections/appendix.tex
This supplement presents geometric reference construction (Appendix~\ref{supp:teacher}), auxiliary architecture and optimization (Appendix~\ref{supp:optimization}), training and evaluation protocols (Appendix~\ref{supp:protocols}), ablation definitions (Appendix~\ref{supp:ablations}), detailed results (Appendix~\ref{supp:results}), and behavioral analyses (Appendix~\ref{supp:behavior}).

\input{sections/supp_reference}
\FloatBarrier
\input{sections/supp_optimization}
\FloatBarrier
\input{sections/supp_protocols}
\FloatBarrier
\input{sections/supp_variants}
\FloatBarrier
\input{sections/supp_results}
\FloatBarrier
\input{sections/supp_behavior}

\FloatBarrier
\input{sections/supp_scope}

%% file: sections/supp_reference.tex
\section{Geometric Reference Construction}
\label{supp:teacher}

\subsection{Target Selection and Mask Construction}
\label{supp:target_masks}

\paragraph{Targets and temporal windows.}
Task semantics and offline selection rules specify a target object or object set for each demonstration.
The selected targets are shared across its training chunks, with multiple targets combined by pixelwise mask union.
A chunk $\mathbf a_{t:t+H-1}$ uses observations and masks at $t$ and $t+H$ to construct the reference.
Padded endpoints are excluded from the geometric loss.

\paragraph{LIBERO masks.}
A task-specific prompt map supplies target descriptions, text aliases, and instance-selection rules for each camera.
SAM3~\citep{ICLR2026_e0982cbc} processes each camera video offline and associates instances across frames through video tracking IDs.
Track selection uses temporal coverage, segmentation confidence, continuity, and image motion; some prompt entries select tracks by maximum motion or area.
Selected instance masks are merged for each frame.
Across cameras, correspondence follows the shared target semantics and view-specific prompts.
Masks, observations, and camera geometry are indexed by episode, frame, and camera order.
The final cache covers 1,712 demonstrations and 277,713 frames from 40 tasks, with two $224\times224$ mask views.

\paragraph{RoboTwin masks.}
A task-to-actor mapping selects scene actors and articulated links.
Simulator instance segmentation provides their binary masks, with multiple targets merged into a union.
The same actor set identifies the targets across cameras.
Masks and camera geometry are obtained during demonstration replay and associated with training RGB by frame index.
The reference is reconstructed from these masks and camera parameters.

\paragraph{Astribot masks.}
The task specifies the target object: the basketball, towel, pens and brushes, or gift.
SAM3 generates target masks from the recorded camera images using these task-specified targets.
For pen storage, the selected pen and brush masks are combined by pixelwise union.
Camera calibration is obtained through the Astribot S1 SDK and combined with recorded joint states and forward kinematics to express the reference in a robot-base-fixed frame.

\subsection{Geometric Reference Configuration}
\label{supp:libero_teacher_config}

\paragraph{Reference coordinates.}
Each camera contributes endpoint-minus-current changes in normalized target-mask centroid coordinates, $\Delta\bar u^{(v)}$ and $\Delta\bar v^{(v)}$, together with the clipped log-area ratio $\delta_A^{(v)}$:
\begin{equation}
\begin{aligned}
\Delta\bar u^{(v)}&=\bar u(M_{t+H}^{(v)})-\bar u(M_t^{(v)}),\\
\Delta\bar v^{(v)}&=\bar v(M_{t+H}^{(v)})-\bar v(M_t^{(v)}),\\
r_A^{(v)}&=\log\frac{A_{t+H}^{(v)}+\varepsilon}{A_t^{(v)}+\varepsilon}.
\end{aligned}
\end{equation}
The area component $\delta_A^{(v)}$ is $r_A^{(v)}$ truncated to $[-2,2]$.
Centroid coordinates lie in $[-1,1]$, and $A_\tau^{(v)}$ is the target mask's image area fraction; $\varepsilon$ ensures numerical stability.
Sparse visual-hull reconstruction combines multi-view silhouette support to estimate a confidence-weighted target centroid at each endpoint.
The corresponding camera poses express both centroids in a common world frame before subtraction, with displacement normalized by $0.2\,\mathrm{m}$ per axis.
The analytic teacher has no trainable parameters.

\begin{table}[htbp]
\centering
\small
\caption{\textbf{Geometric reference construction settings.} The reprojection scale uses normalized image coordinates; $\dagger$ denotes the additional endpoint check used in LIBERO.}
\label{tab:libero_teacher_settings}
\setlength{\tabcolsep}{8pt}
\begin{tabular}{@{}p{0.61\linewidth}p{0.31\linewidth}@{}}
\toprule
Setting & Value\\
\midrule
Minimum views / maximum view slots & 2 / 3\\
World-displacement normalization $(x,y,z)$ & $(0.2,0.2,0.2)\,\mathrm{m}$\\
Minimum mask area fraction & $10^{-4}$\\
Log-area-change clipping magnitude & 2.0\\
Maximum retained points / ray seeds & 8 / 16\\
Depth candidates / depth range & 64 / $[0.1,2.0]\,\mathrm{m}$\\
Mask-support threshold & 0.1\\
Foreground threshold & 0.01\\
Minimum points per reconstruction & 2\\
Parallax sine scale & 0.1\\
Endpoint reprojection-consistency scale$^\dagger$ & 0.2\\
Minimum reprojection confidence / views$^\dagger$ & 0.1 / 2\\
\bottomrule
\end{tabular}
\end{table}

\paragraph{Validity and confidence.}
A 2D reference requires valid masks and camera views at both endpoints, with each target mask occupying at least $10^{-4}$ of the image.
Its paired confidence is the smaller endpoint confidence.
A 3D reference requires valid reconstructions at both endpoints; confidence incorporates the supported points and reconstruction coverage.
LIBERO additionally checks endpoint reprojection consistency using the settings marked in Table~\ref{tab:libero_teacher_settings}; RoboTwin uses the reconstruction-validity criteria.
Invalid dimensions receive zero auxiliary weight, while the corresponding windows retain the native image and action objectives under their padding rules.
Masks are used only to construct the training reference and are neither policy inputs nor prediction targets.

\subsection{Reference Availability}
\label{supp:reference_availability}

\paragraph{Offline 3D reference availability.}
We evaluate 3D reference availability on 4,096 task-balanced windows from each simulation dataset before random training augmentation and noise gating (Table~\ref{tab:reference_availability}).
For LIBERO, clipped terminal endpoints are evaluated directly.
For RoboTwin, windows are sampled from the 2,500-episode collection before its training--validation split, with endpoint-padding validity checks applied.
The reported rates measure reference availability in these sampled windows.

\begin{table}[!htbp]
\centering
\small
\caption{\textbf{Offline 3D reference availability in simulation.}
Counts are valid reconstructed references among sampled windows.}
\label{tab:reference_availability}
\setlength{\tabcolsep}{8pt}
\begin{tabular}{@{}lrrr@{}}
\toprule
Dataset / suite & Sampled windows & Valid 3D & Availability (\%)\\
\midrule
LIBERO Spatial & 1,020 & 152 & 14.90\\
LIBERO Object & 1,020 & 389 & 38.14\\
LIBERO Goal & 1,026 & 284 & 27.68\\
LIBERO Long & 1,030 & 94 & 9.13\\
\addlinespace[2pt]
LIBERO overall & 4,096 & 919 & 22.44\\
RoboTwin2.0 & 4,096 & 3,085 & 75.32\\
\bottomrule
\end{tabular}
\end{table}

\paragraph{Astribot reference availability.}
Table~\ref{tab:real_reference_availability} reports validity over all training-window starts in each cache, using endpoint $\min(t+16,T-1)$ for an episode of length $T$, before training-time gating.

\begin{table}[!htbp]
\centering
\small
\caption{\textbf{Candidate 3D reference availability in Astribot training caches.}
Each row corresponds to a separately trained task model.}
\label{tab:real_reference_availability}
\setlength{\tabcolsep}{8pt}
\begin{tabular}{@{}lrrr@{}}
\toprule
Task & Training starts & Valid candidate 3D & Availability (\%)\\
\midrule
Basketball placement & 182,952 & 12,119 & 6.62\\
Towel folding & 266,022 & 59,699 & 22.44\\
Pen storage & 301,732 & 55,150 & 18.28\\
Gift packing & 335,836 & 38,573 & 11.49\\
\bottomrule
\end{tabular}
\end{table}

%% file: sections/supp_optimization.tex
\section{Auxiliary Architecture and Optimization}
\label{supp:optimization}

\subsection{Auxiliary Heads}
\label{supp:libero_heads}

\paragraph{Inputs and architecture.}
The visual and action heads share a conditional-difference architecture with independent parameters.
Both receive current visual tokens with 128 channels as context $c$.
Their conditions $u$ are the predicted clean endpoint latent minus the current latent for $H_{\mathrm{edit}}$, and the normalized predicted action chunk in $\mathbb{R}^{H\times d_a}$ for $H_{\mathrm{action}}$.
These are one-step clean estimates during flow-matching training, computed from noisy demonstration targets.

Each head attention-pools its context and condition separately.
The context encoder applies LayerNorm, a linear projection to 256 channels, and SiLU.
The condition encoder combines a normalized linear projection with a magnitude branch based on $\log(1+\operatorname{RMS}(u))$.
The encoded vectors are concatenated and passed through a $512\rightarrow256\rightarrow D_e$ multilayer perceptron.
The output is a difference evaluated with shared parameters within each head:
\begin{equation}
H(c,u)=f(c,u)-f(c,0).
\label{eq:supp_difference_head}
\end{equation}
This construction gives a zero response at a zero condition input.
For the action head, zero is defined in normalized action coordinates and does not necessarily specify a physical hold action.
The effect representation reserves up to three camera views, giving $D_e=3V_{\max}+3=12$ for $V_{\max}=3$.
View slots without observations are marked invalid and excluded from the auxiliary losses.

\paragraph{Parameter count.}
Table~\ref{tab:libero_head_parameters} gives the counts for $d_a=7$ and $D_e=12$.
The two heads contain 371,629 trainable parameters in this setting; their architecture is shared across the evaluated settings.
The action-head parameter count varies with $d_a$, while the architecture remains the same.
Both heads are discarded for action-only deployment.

\begin{table}[htbp]
\centering
\small
\caption{\textbf{Auxiliary-head parameters for seven-dimensional actions ($d_a=7$).}
Counts include biases, LayerNorm, attention pooling, and the magnitude projection, and exclude the WAM backbone.}
\label{tab:libero_head_parameters}
\setlength{\tabcolsep}{10pt}
\begin{tabular}{@{}lrr@{}}
\toprule
Submodule & $H_{\mathrm{edit}}$ & $H_{\mathrm{action}}$ ($d_a=7$)\\
\midrule
Context attention pooling & 128 & 128\\
Condition attention pooling & 128 & 7\\
Context encoder & 33,280 & 33,280\\
Condition LayerNorm & 256 & 14\\
Condition projection & 33,024 & 2,048\\
Condition magnitude projection & 256 & 256\\
Predictor & 134,412 & 134,412\\
\midrule
Total per head & 201,484 & 170,145\\
\bottomrule
\end{tabular}
\end{table}

\paragraph{Gradient paths.}
The direct context input to each head is detached, while predicted endpoint latents and actions retain gradients to the policy.
These gradients can reach shared backbone computations that depend on the current scene.
Teacher values, validity indicators, and confidence weights do not receive gradients.

\subsection{Training Procedure}
\label{supp:training_algorithm}

Algorithm~\ref{alg:gae_training} describes joint training with geometric supervision.
The geometric reference, validity, and confidence are constructed from endpoint masks and camera geometry, or loaded from precomputed references.
Spatial augmentation transforms the observations and their geometric annotations consistently.
The noise gate selects samples whose image and action noise levels both lie in $[0.05,0.9]$, with uniform weighting inside this band.
The weighted reduction aggregates valid dimensions across the global batch; each window retains its native image and action supervision.

\ifdefined\gaetrainingalgorithm\else
  \floatstyle{ruled}
  \newfloat{gaetrainingalgorithm}{tbp}{loa}
  \floatname{gaetrainingalgorithm}{Algorithm}
  \floatstyle{plain}
\fi

\begin{gaetrainingalgorithm}[!htbp]
\caption{Gae-WAM training with geometric action effect supervision.}
\label{alg:gae_training}
\small
\textbf{Inputs:} Demonstrations with endpoint masks and camera calibration or precomputed geometric references; trainable WAM parameters $\theta$;
head parameters $\phi_e,\phi_a$; frozen VAE encoder $E$; loss weights and warmup schedule $\alpha(k)$.
\begin{enumerate}[label=\arabic*:,leftmargin=1.9em,labelsep=0.5em,itemsep=0.5pt,parsep=0pt,topsep=4pt]
\item \textbf{for} optimization step $k=1,\ldots,K$ \textbf{do}
\item \hspace*{1em}Sample $(O_t,\ell,q_t,\mathbf a^*,O_{t+H}^*)$ and the corresponding geometric annotations.
\item \hspace*{1em}Apply configured augmentation to the observations.
\item \hspace*{1em}Construct $(e^*,\nu^*,\kappa^*)$ from correspondingly transformed masks and camera geometry, or transform the precomputed reference consistently.
\item \hspace*{1em}$z_t\gets E(O_t)$; \quad $z_{\mathrm{end}}^*\gets E(O_{t+H}^*)$.
\item \hspace*{1em}Sample $\sigma_z,\sigma_a,\epsilon_z,\epsilon_a$ following the benchmark's training configuration.
\item \hspace*{1em}$z_{\sigma_z}\gets(1-\sigma_z)z_{\mathrm{end}}^*+\sigma_z\epsilon_z$; \quad $\mathbf a_{\sigma_a}\gets(1-\sigma_a)\mathbf a^*+\sigma_a\epsilon_a$.
\item \hspace*{1em}Predict $\hat v_{\mathrm{img}},\hat v_{\mathrm{act}}$ from the noisy inputs, conditioned on $z_t,\ell,q_t,\sigma_z,\sigma_a$.
\item \hspace*{1em}Compute $\mathcal L_{\mathrm{img}}$ and $\mathcal L_{\mathrm{act}}$ with targets $\epsilon_z-z_{\mathrm{end}}^*$ and $\epsilon_a-\mathbf a^*$.
\item \hspace*{1em}$\hat z_{\mathrm{end}}\gets z_{\sigma_z}-\sigma_z\hat v_{\mathrm{img}}$; \quad $\hat{\mathbf a}\gets\mathbf a_{\sigma_a}-\sigma_a\hat v_{\mathrm{act}}$.
\item \hspace*{1em}$\bar z_t\gets\operatorname{sg}(z_t)$; \quad $\Delta\hat z\gets\hat z_{\mathrm{end}}-\bar z_t$.
\item \hspace*{1em}$e_{\mathrm{edit}}\gets H_{\mathrm{edit},\phi_e}(\bar z_t,\Delta\hat z)$; \quad $e_{\mathrm{action}}\gets H_{\mathrm{action},\phi_a}(\bar z_t,\hat{\mathbf a})$.
\item \hspace*{1em}$\chi_n\gets\operatorname{WindowValid}(n)\,\operatorname{NoiseGate}(\sigma_{z,n},\sigma_{a,n})$; \quad $\omega_{n,d}\gets\chi_n\nu^*_{n,d}\kappa^*_{n,d}$.
\item \hspace*{1em}Define $D_\omega(x,y)=\dfrac{\sum_{n,d}\omega_{n,d}\rho_\beta(x_{n,d}-y_{n,d})}{\sum_{n,d}\omega_{n,d}+\varepsilon}$.
\item \hspace*{1em}$\mathcal L_{\mathrm{ground}}\gets\lambda_e D_\omega(e_{\mathrm{edit}},e^*)+\lambda_a D_\omega(e_{\mathrm{action}},e^*)$.
\item \hspace*{1em}$\mathcal L_{\mathrm{cons}}\gets\tfrac12D_\omega(e_{\mathrm{edit}},\operatorname{sg}(e_{\mathrm{action}}))
  +\tfrac12D_\omega(\operatorname{sg}(e_{\mathrm{edit}}),e_{\mathrm{action}})$.
\item \hspace*{1em}$\mathcal L_{\mathrm{WAM}}\gets\lambda_{\mathrm{img}}\mathcal L_{\mathrm{img}}+\lambda_{\mathrm{act}}\mathcal L_{\mathrm{act}}$.
\item \hspace*{1em}$\mathcal L\gets\mathcal L_{\mathrm{WAM}}+\lambda_E\alpha(k)(\mathcal L_{\mathrm{ground}}+\lambda_c\mathcal L_{\mathrm{cons}})$.
\item \hspace*{1em}Update $\theta,\phi_e,\phi_a$ jointly using $\nabla\mathcal L$.
\item \textbf{end for}
\end{enumerate}
\textbf{Deployment:} Retain the trained WAM and follow ImageWAM's action-generation procedure.
\end{gaetrainingalgorithm}

Here, $\operatorname{sg}$ stops gradients and $\rho_\beta$ denotes Smooth-$L_1$. $\operatorname{WindowValid}$ excludes padded endpoints and windows with no valid actions from auxiliary supervision.
Only the direct auxiliary current-context input is detached; endpoint and action predictions retain gradients, including through shared backbone computations that depend on the scene.
The symmetric terms stop gradients through their respective targets, and $\alpha(k)$ increases linearly during warmup.

%% file: sections/supp_protocols.tex
\section{Training and Evaluation Protocols}
\label{supp:protocols}
\label{supp:repro}
For the matched simulation comparisons, ImageWAM and Gae-WAM share demonstrations, base initialization, training budget, deployment inputs, and evaluation settings.
The geometric objectives are added during joint image--action training.
Published baseline results are identified by their literature sources below.

\subsection{LIBERO and LIBERO-Plus}
\label{supp:impl}
\paragraph{Data and initialization.}
The matched LIBERO runs use 40 tasks, 1,712 demonstrations, and 277,713 frames from the Fast-WAM MuJoCo3.3.2 preprocessing.
Table~\ref{tab:libero_base_settings} specifies the base optimizer and sampling settings.
ImageWAM and Gae-WAM are trained from the same FLUX.2 Klein 4B, autoencoder, and LIBERO ActionDiT base initialization.

\begin{table}[htbp]
\centering
\small
\caption{\textbf{Shared LIBERO training and deployment configuration.}}
\label{tab:libero_base_settings}
\setlength{\tabcolsep}{8pt}
\begin{tabular}{@{}p{0.47\linewidth}p{0.45\linewidth}@{}}
\toprule
Setting & Value\\
\midrule
Training budget & 34,720 optimizer steps; 10 epochs\\
Batch / GPUs / gradient accumulation & 80 global; 10 per GPU; 8 GPUs; 1\\
Precision & BF16\\
Optimizer & AdamW; $\beta_1=0.9$, $\beta_2=0.95$\\
Weight decay & 0.01\\
Learning rate, backbone and heads & $10^{-4}$\\
Learning-rate schedule & 1,736-step warmup; cosine decay to $10^{-6}$\\
Gradient-norm clipping & 1.0\\
Image / action loss weights & 0.5 / 1.0\\
Qwen context length & 512\\
Camera inputs & Fixed external and wrist, concatenated in fixed order\\
Image resolution & $224\times224$ per view\\
Action dimension & 7\\
Data / action window & 17 frames / 16 actions\\
Observation endpoints & Current frame and frame $t+16$\\
Deployment & Action-only; execute 12 actions, then replan\\
\bottomrule
\end{tabular}
\end{table}

\paragraph{Auxiliary optimization.}
The auxiliary weights are $\lambda_E=0.02$, $\lambda_e=\lambda_a=1$, and $\lambda_c=0.5$, giving
\begin{equation}
\begin{aligned}
\mathcal L={}&0.5\mathcal L_{\mathrm{img}}+\mathcal L_{\mathrm{act}}\\
&+0.02\,\alpha(k)\left[
D_\omega(e_{\mathrm{edit}},e^*)+
D_\omega(e_{\mathrm{action}},e^*)+
0.5\mathcal L_{\mathrm{cons}}\right],\\
\mathcal L_{\mathrm{cons}}={}&\tfrac12\left[
D_\omega(e_{\mathrm{edit}},\operatorname{sg}(e_{\mathrm{action}}))+
D_\omega(e_{\mathrm{action}},\operatorname{sg}(e_{\mathrm{edit}}))
\right],
\end{aligned}
\label{eq:supp_libero_loss}
\end{equation}
where $\alpha(k)=\min(k/100,1)$ for optimization step $k\geq1$.
The 100-step auxiliary ramp is distinct from the learning-rate warmup.

\begin{table}[htbp]
\centering
\small
\caption{\textbf{LIBERO auxiliary optimization settings.} These settings describe Gae-WAM; the RoboTwin configuration is reported separately.}
\label{tab:libero_auxiliary_settings}
\setlength{\tabcolsep}{8pt}
\begin{tabular}{@{}p{0.57\linewidth}p{0.35\linewidth}@{}}
\toprule
Setting & Value\\
\midrule
Edit / action grounding weights & 1.0 / 1.0\\
Relative agreement weight & 0.5\\
Overall auxiliary weight & 0.02\\
Auxiliary start / ramp & Step 0 / 100 steps\\
Smooth-$L_1$ transition parameter $\beta$ & 0.1\\
Image and action noise range & Both in $[0.05,0.9]$\\
Noise weighting & Uniform within the admissible band\\
Reduction & Global weighted mean across ranks\\
\bottomrule
\end{tabular}
\end{table}

\paragraph{Observations and camera geometry.}
LIBERO uses a fixed external camera and a wrist camera, leaving the third camera slot invalid.
At $224\times224$ resolution, one normalized centroid-coordinate unit corresponds to 111.5 pixels.
The wrist-camera pose at each endpoint is obtained by composing the frame-dependent end-effector pose with the fixed end-effector-to-camera transform.
Both endpoint reconstructions must satisfy the reprojection-consistency criterion, with a scale of 0.2 in normalized image coordinates, minimum confidence 0.1, and at least two views.
The 3D confidence combines point confidence, reconstruction coverage, and endpoint reprojection consistency.

\paragraph{Evaluation protocol.}
For ImageWAM, DirectAlign, Grounding-only, and Gae-WAM, we train three independent models with seeds 42, 43, and 44 and evaluate every final step-34,720 checkpoint with evaluation seeds 42, 43, and 44. Each training--evaluation seed pair contributes 1,000 LIBERO rollouts (250 per suite) and one rollout for each of 10,030 LIBERO-Plus instances. The main benchmark comparisons and auxiliary-objective ablations pool successful and total rollouts over all nine seed pairs, giving 9,000 LIBERO and 90,270 LIBERO-Plus rollouts per method. Appendix~\ref{supp:multiseed} reports results by training and evaluation seed, and Appendix~\ref{supp:grounding} examines cross-branch consistency.

The shared-representation comparison with FullAlign and 2D-only uses training seed 42 for every method and evaluation seeds 42, 43, and 44, giving 3,000 LIBERO and 30,090 LIBERO-Plus rollouts per method. Appendix~\ref{supp:perseed} reports these six-method results by evaluation seed, and Appendix~\ref{supp:sixmethods} gives their suite and difficulty breakdowns.

LIBERO and LIBERO-Plus inference uses a 512-token Qwen context, a 16-step action horizon, replanning every 12 steps, 10 denoising steps, and a 30-step wait after reset. Gripper commands are binarized. \footnote{For Grounding-only trained with seed 42 and evaluated with seed 44, environment initialization allowed up to eight attempts per instance; each instance received one policy rollout.}

\subsection{RoboTwin 2.0}
\label{supp:robotwin}

\paragraph{Data and initialization.}
The RoboTwin2.0 Clean-to-Randomized (C2R) protocol uses 50 clean demonstrations per task across 50 tasks, giving 2,500 clean episodes~\citep{chen2026robotwin}.
We split these episodes into 2,475 training and 25 validation episodes and use clean data for both subsets.
ImageWAM and Gae-WAM start from the same FLUX.2-klein-base-4B, VAE, and RoboTwin ActionDiT initialization weights.
Each model is trained for the full 30,000-step budget from this shared initialization.
Both methods use the RoboTwin training settings in Table~\ref{tab:robotwin_training}.

\paragraph{Shared training configuration.}
Table~\ref{tab:robotwin_training} lists the settings shared by ImageWAM and Gae-WAM.
Inputs comprise the main camera and both wrist cameras.
The action and proprioceptive vectors each have 14 dimensions.
The RoboTwin text configuration uses cached Qwen features with a context length of 128.
Both methods apply the same data augmentation with probability 0.5, including color jitter, gamma adjustment, noise, and geometrically consistent cropping and rotation.
For Gae-WAM, spatial augmentations also transform the corresponding geometric references.

\begin{table}[t]
\centering
\caption{\textbf{Shared RoboTwin2.0 training settings.}
ImageWAM and Gae-WAM use the same data split, initialization, optimization, and augmentation settings.}
\label{tab:robotwin_training}
\small
\setlength{\tabcolsep}{6pt}
\renewcommand{\arraystretch}{1.12}
\begin{tabular}{@{}p{0.34\linewidth}p{0.61\linewidth}@{}}
\toprule
Setting & Value\\
\midrule
Training / validation episodes & 2,475 / 25, all from clean demonstrations\\
Training seed & 42\\
Optimizer steps & 30,000\\
Hardware per model & $8\times$ H100 80GB\\
Global batch size & 384: 12 per GPU, 8 GPUs, 4 accumulation steps\\
Precision / distributed strategy & BF16 / DeepSpeed ZeRO-1\\
Optimizer & AdamW, $\beta=(0.9,0.95)$, weight decay $0.01$\\
Gradient clipping & 1.0\\
Peak action / proprioception learning rate & $10^{-4}$\\
Peak visual learning rate & $3\times10^{-5}$\\
Learning-rate schedule & 1,500 warmup steps, then cosine decay over the remainder of the 30,000-step schedule; minimum $10^{-6}$\\
Image / action loss weights & 0.5 / 1.0\\
Action horizon & 16\\
Action / proprioception dimensions & 14 / 14\\
Camera inputs & Main camera, left wrist, right wrist\\
Qwen context length & 128, with cached text features\\
Augmentation probability & 0.5\\
Evaluation checkpoint & Final training step (30,000)\\
\bottomrule
\end{tabular}
\end{table}

\paragraph{Auxiliary optimization.}
Table~\ref{tab:robotwin_geometric} gives the auxiliary optimization settings.
The shared heads and geometric construction are described in Appendices~\ref{supp:optimization} and~\ref{supp:teacher}.

\begin{table}[t]
\centering
\caption{\textbf{Gae-WAM auxiliary settings on RoboTwin2.0.}
The loss weights follow the notation in the method section.}
\label{tab:robotwin_geometric}
\small
\setlength{\tabcolsep}{6pt}
\renewcommand{\arraystretch}{1.12}
\begin{tabular}{@{}p{0.54\linewidth}p{0.41\linewidth}@{}}
\toprule
Setting & Value\\
\midrule
Geometric reference & Per-view 2D changes and estimated 3D displacement\\
Visual grounding weight $\lambda_e$ & 1.0\\
Action grounding weight $\lambda_a$ & 1.0\\
Consistency weight $\lambda_c$ & 0.25\\
Overall auxiliary weight $\lambda_E$ & 0.01\\
Auxiliary-loss ramp $\alpha(k)$ & Linear increase over the first 1,500 steps\\
Effect-head learning rate & $10^{-4}$\\
Head hidden dimension & 256\\
Training mode & Joint optimization\\
Auxiliary noise range & $[0.05,0.9]$\\
\bottomrule
\end{tabular}
\end{table}

\paragraph{Evaluation.}
Both models are evaluated using their final step-30,000 checkpoint and evaluation seed 42.
Each model performs 100 rollouts per task under Clean (Easy) and Randomized (Hard) conditions, giving 5,000 rollouts per condition and 10,000 in total.
The reported average weights the two conditions equally.
Inference uses the action-only path with a 16-step action horizon, replanning every 16 steps, 10 denoising steps, and a text classifier-free guidance scale of 1.0.
Evaluation follows the benchmark's unseen-instruction protocol.
The geometric reference constructor and effect heads are inactive during inference.

\subsection{Astribot S1}
\label{supp:real}
\begin{figure}[!htbp]
\centering
\includegraphics[width=0.90\linewidth]{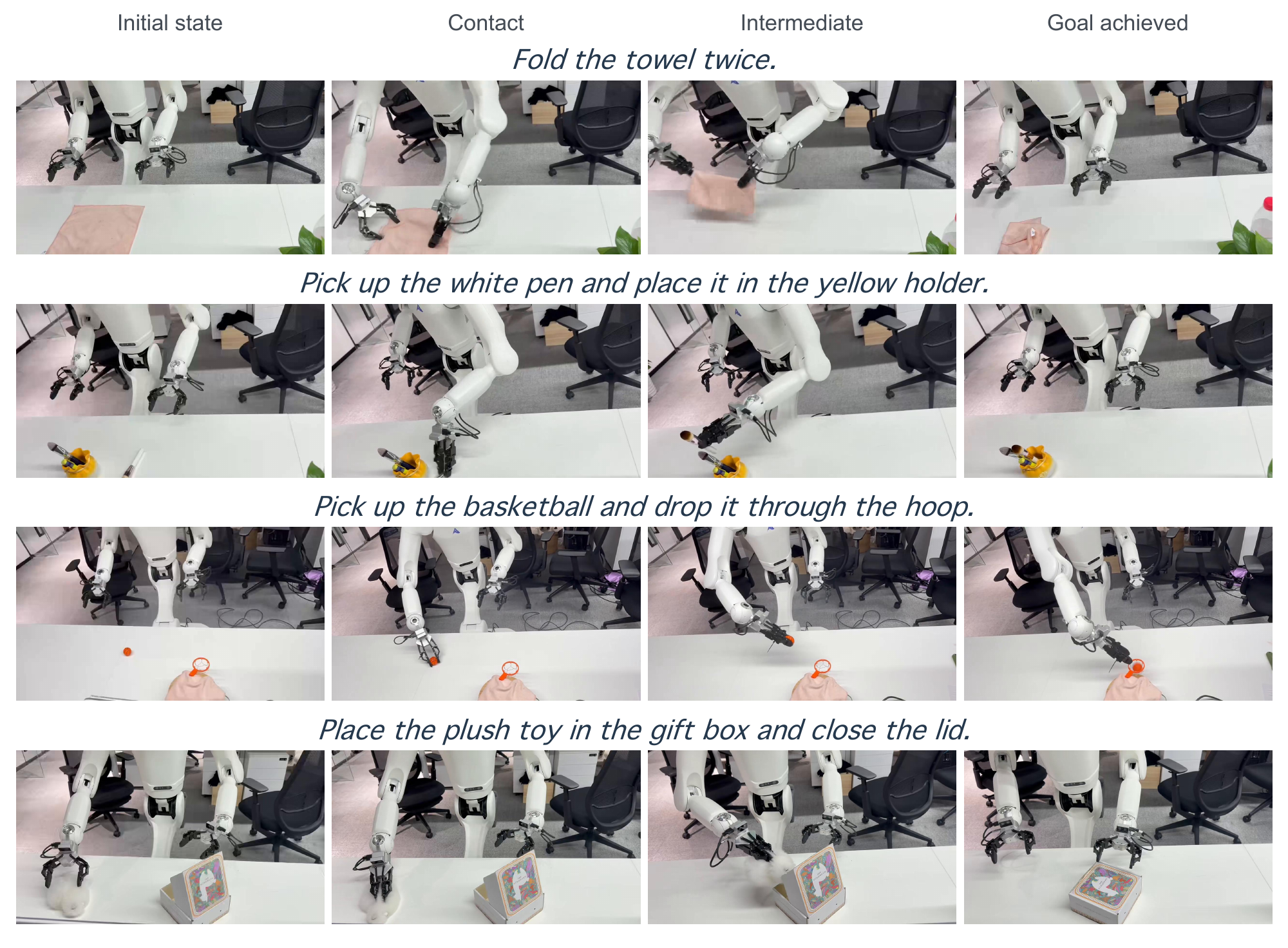}
\caption{\textbf{Real-world manipulation on Astribot S1.} Rows show towel folding, pen storage, basketball placement, and gift packing. Columns show the initial state, contact, an intermediate stage, and completion.}
\label{fig:supp_real_keyframes}
\end{figure}

\paragraph{Platform and shared comparison.}
ImageWAM and Gae-WAM share demonstrations, deployment inputs, and initial conditions on the Astribot S1 dual-arm platform.
A separate policy is trained for each task and method.
Table~\ref{tab:astribot_protocol} summarizes the data and evaluation setup.
We evaluate each method on four tasks, with 30 trials per task (120 per method).
Figure~\ref{fig:supp_real_keyframes} shows representative keyframes.

\begin{table}[htbp]
\centering\small
\caption{\textbf{Astribot S1 training-data and evaluation protocol.}}
\label{tab:astribot_protocol}
\setlength{\tabcolsep}{8pt}
\begin{tabular}{@{}p{0.35\linewidth}p{0.57\linewidth}@{}}
\toprule
Setting & Protocol\\
\midrule
Platform & Astribot S1 dual-arm robot\\
Training unit & One policy per task and method; four tasks\\
Demonstrations & Shared by ImageWAM and Gae-WAM within each task\\
Target masks & Task-specified targets segmented with SAM3\\
Camera geometry & SDK calibration, recorded joint states, and forward kinematics\\
Evaluation & 30 trials per task and method; 120 per method\\
Comparison & Shared deployment inputs and initial conditions\\
\bottomrule
\end{tabular}
\end{table}

\paragraph{Fold Towel.}
The robot folds the towel twice and releases it in the demonstrated final configuration. The task involves fabric deformation and changes in projected extent.

\paragraph{Pen Storage.}
The robot grasps a target pen, transports it to the designated holder, aligns it with the opening, and releases it inside. Success requires the pen to remain in the holder after release. This task tests transport and orientation-sensitive placement at a narrow opening.

\paragraph{Pack Gift.}
The robot grasps the gift, places it inside the designated box, and closes the lid. Success requires the gift to remain inside with the lid closed.

\paragraph{Basketball Placement.}
The robot grasps a toy basketball, moves it above the hoop, and releases it through the opening. Success requires the ball to pass through the hoop after release. This task tests grasp retention and controlled release of a rounded object.

\FloatBarrier
\subsection{Baseline Sources and Pretraining}
\label{supp:baseline_sources}
\paragraph{Standard LIBERO.}
The main-paper LIBERO comparison reports $\pi_{0.5}$, Motus, LingBot-VA, and Fast-WAM using the comparison in \citet{yuan2026fastwamworldactionmodels}.
For RynnVLA-002, we use the continuous-action model at $256\times256$ image resolution~\citep{cen2026rynnvla002unifiedvisionlanguageactionworld}.
Its four suite rates are $99.0\%$, $99.8\%$, $96.4\%$, and $94.4\%$, with a $97.4\%$ average.
Our ImageWAM and Gae-WAM rows pool three training seeds and three evaluation seeds per trained checkpoint, as detailed in Appendix~\ref{supp:multiseed}.

\paragraph{LIBERO-Plus.}
OpenVLA-OFT and $\pi_0$-FAST rates follow \citet{Fei_2026_CVPR}.
SG-WAM rates follow \citet{zhao2026sgwamselfguidedworldmodeling}, and Cosmos Policy and $\pi_{0.5}$ rates follow \citet{zhang2026worldactionmodelsgeneralize}.
ImageWAM and Gae-WAM are trained and evaluated under the shared protocol in Appendix~\ref{supp:repro}.

\paragraph{RoboTwin2.0.}
The main table groups methods using clean-only downstream training; randomized downstream demonstrations define a different training condition.
The C2R rates for StarVLA~\citep{community2026starvlalegolikecodebasevisionlanguageaction}, GR00T-N1.7~\citep{groot17modelcard}, and $\pi_{0.5}$~\citep{pmlr-v305-black25a} are reported by \citet{yuan2026qwenrobotmaniptechnicalreportalignment}.
Fast-WAM~\citep{yuan2026fastwamworldactionmodels} and AHA-WAM~\citep{cai2026ahawamasynchronoushorizonadaptiveworldactionmodeling} use the clean-only results from the official OpenWAM benchmark repository~\citep{openwamresults}: $77.8/1.9/39.9\%$ and $64.3/3.2/33.8\%$ for Clean/Randomized/Avg., respectively.
ImageWAM and Gae-WAM follow the shared training and evaluation protocol above.

\paragraph{Robot-policy pretraining.}
Robot-policy pretraining refers to training on robot actions or trajectories before downstream benchmark training.
This is distinct from the image, video, or vision--language initialization of the backbone.
Motus, LingBot-VA, $\pi_{0.5}$, OpenVLA-OFT, and $\pi_0$-FAST use robot-policy pretraining. GR00T-N1.7 uses cross-embodiment robot pretraining~\citep{groot17modelcard}.
RynnVLA-002, Fast-WAM, AHA-WAM, SG-WAM, Cosmos Policy, and our matched ImageWAM and Gae-WAM comparisons use no additional robot-policy pretraining for the reported simulation results.
The StarVLA row uses the configuration evaluated in \citet{yuan2026qwenrobotmaniptechnicalreportalignment}, without additional robot-policy pretraining.

\subsection{Training Cost and Cache Storage}
\label{supp:libero_cost}

\paragraph{Training time.}
On eight NVIDIA A800 GPUs, the measured training times are 23.60 hours for ImageWAM and 24.21 hours for Gae-WAM, corresponding to a 2.6\% increase in wall-clock time.\footnote{Timing spans optimizer steps 10--34,720.}

\paragraph{Cache storage.}
For the LIBERO dataset, the target-mask and camera-geometry annotations occupy approximately 3.573\,GB of disk storage and are reused across training epochs and independent training runs.

\paragraph{Reference preparation.}
The measured mask-preparation workflow takes approximately 3 minutes per complete demonstration, with target-mask generation accounting for most of the time.
Each trajectory supplies reusable annotations for multiple action windows.
During LIBERO training, analytic geometry is computed online from cached endpoint masks and calibration, with spatial augmentation applied consistently.
Astribot uses precomputed geometric references.
SAM3 runs during offline annotation preparation.

%% file: sections/supp_variants.tex
\section{Ablation Variants}
\label{supp:ablations}
\label{supp:variant_definitions}

All variants use ImageWAM as the base policy and retain its native endpoint-image and action objectives.
Auxiliary components are used during training, while deployment follows ImageWAM's action-generation procedure.

\paragraph{ImageWAM.}
ImageWAM jointly learns endpoint-image and action prediction using its native objectives.
It provides the shared backbone for the ablations, with no additional auxiliary prediction target, reference-grounding loss, or cross-branch alignment loss.

\paragraph{Gae-WAM.}
Gae-WAM uses a shared target comprising per-view target-centroid and projected-area changes and reconstructed world-frame displacement.
Two heads estimate this target from the predicted visual change and action chunk, conditioned on the current latent.
Both estimates receive reference grounding and cross-branch consistency.

\paragraph{DirectAlign.}
DirectAlign maps the visual and action predictions to freely learned low-dimensional representations and aligns the two outputs.
It retains the native image and action objectives but uses no observation-derived auxiliary target or reference-grounding loss.

\paragraph{FullAlign.}
\label{supp:fullalign}
FullAlign uses the ground-truth endpoint encoded by the frozen VAE and spatially pooled into a scene-level grid as its shared target.
The visual estimate directly pools the predicted clean endpoint latent; an action-conditioned head predicts the same grid from the current latent and predicted action chunk.
Reference grounding supervises both estimates, with cross-branch consistency between them.

\paragraph{Gae-WAM (2D-only).}
The 2D-only variant retains both auxiliary heads, reference grounding, and cross-branch consistency.
Its shared target contains only camera-relative target-centroid and projected-area changes in each view, excluding the world-frame displacement component used by Gae-WAM.

\paragraph{Grounding-only.}
Grounding-only retains both geometric effect heads and the full observation-derived 2D+3D reference used by Gae-WAM.
Reference grounding supervises each estimate independently, while the cross-branch consistency loss is disabled by setting $\lambda_c=0$.

\paragraph{GT-3D.}
GT-3D retains Gae-WAM's 2D reference, auxiliary heads, reference grounding, and cross-branch consistency.
It replaces reconstructed displacement with simulator-derived target-object displacement over the same action-chunk horizon and in the same world frame, using positions obtained by restoring demonstration states.

%% file: sections/supp_results.tex
\section{Additional Experimental Results}
\label{supp:results}

\subsection{Results Across Training and Evaluation Seeds}
\label{supp:multiseed}
We compare ImageWAM, DirectAlign, Grounding-only, and Gae-WAM using three independently trained checkpoints per method, with training seeds 42, 43, and 44.
Every final step-34,720 checkpoint is evaluated with seeds 42, 43, and 44 on both benchmarks.
Table~\ref{tab:multiseed_training} pools the three evaluations of each trained checkpoint; Tables~\ref{tab:multiseed_libero_evaluation} and~\ref{tab:multiseed_plus_evaluation} report each training--evaluation seed pair.

\begin{table}[htbp]
\centering\small
\caption{\textbf{Success across training seeds (\%).} Each individual training-seed row pools three evaluation seeds: 3,000 LIBERO or 30,090 LIBERO-Plus rollouts per method. The pooled rows contain 9,000 and 90,270 rollouts, respectively.}
\label{tab:multiseed_training}
\setlength{\tabcolsep}{7pt}
\begin{tabular}{@{}llrrrr@{}}
\toprule
Benchmark & Training seed & ImageWAM & DirectAlign & Grounding-only & Gae-WAM\\
\midrule
LIBERO & 42 & 97.93 & 97.50 & 98.17 & 98.10\\
 & 43 & 97.13 & 97.20 & 97.17 & 97.47\\
 & 44 & 97.17 & 96.87 & 97.60 & 97.40\\
\rowcolor{oursrow}
 & Pooled & 97.41 & 97.19 & 97.64 & 97.66\\
\midrule
LIBERO-Plus & 42 & 80.31 & 80.96 & 80.63 & 81.18\\
 & 43 & 81.66 & 79.80 & 81.50 & 82.12\\
 & 44 & 80.55 & 75.18 & 80.85 & 81.98\\
\rowcolor{oursrow}
 & Pooled & 80.84 & 78.65 & 80.99 & 81.76\\
\bottomrule
\end{tabular}
\end{table}

\begin{table}[htbp]
\centering\small
\caption{\textbf{LIBERO success for each training--evaluation seed pair (\%).} Each entry uses 1,000 rollouts.}
\label{tab:multiseed_libero_evaluation}
\setlength{\tabcolsep}{8pt}
\begin{tabular}{@{}rrrrrr@{}}
\toprule
Training seed & Evaluation seed & ImageWAM & DirectAlign & Grounding-only & Gae-WAM\\
\midrule
42 & 42 & 98.00 & 97.20 & 98.00 & 98.20\\
42 & 43 & 97.70 & 98.20 & 98.40 & 97.60\\
42 & 44 & 98.10 & 97.10 & 98.10 & 98.50\\
\addlinespace[3pt]
43 & 42 & 97.40 & 97.20 & 97.80 & 97.60\\
43 & 43 & 97.00 & 96.70 & 96.40 & 97.30\\
43 & 44 & 97.00 & 97.70 & 97.30 & 97.50\\
\addlinespace[3pt]
44 & 42 & 97.50 & 96.60 & 98.20 & 97.20\\
44 & 43 & 96.70 & 96.90 & 97.40 & 97.60\\
44 & 44 & 97.30 & 97.10 & 97.20 & 97.40\\
\bottomrule
\end{tabular}
\end{table}

\begin{table}[htbp]
\centering\small
\caption{\textbf{LIBERO-Plus success for each training--evaluation seed pair (\%).} Each entry uses 10,030 rollouts.}
\label{tab:multiseed_plus_evaluation}
\setlength{\tabcolsep}{8pt}
\begin{tabular}{@{}rrrrrr@{}}
\toprule
Training seed & Evaluation seed & ImageWAM & DirectAlign & Grounding-only & Gae-WAM\\
\midrule
42 & 42 & 80.54 & 80.76 & 80.40 & 81.28\\
42 & 43 & 79.99 & 81.03 & 80.94 & 81.32\\
42 & 44 & 80.40 & 81.09 & 80.57 & 80.96\\
\addlinespace[3pt]
43 & 42 & 82.14 & 79.50 & 81.67 & 82.18\\
43 & 43 & 82.13 & 80.41 & 81.96 & 82.25\\
43 & 44 & 80.70 & 79.49 & 80.85 & 81.92\\
\addlinespace[3pt]
44 & 42 & 80.09 & 75.21 & 80.37 & 82.39\\
44 & 43 & 80.78 & 74.90 & 81.24 & 81.87\\
44 & 44 & 80.77 & 75.42 & 80.95 & 81.67\\
\bottomrule
\end{tabular}
\end{table}

\paragraph{Comparison across training seeds.}
Table~\ref{tab:multiseed_axes} reports the four-method comparison over three training seeds and three evaluation seeds per checkpoint.
Camera-view and robot-initial-state success improve over ImageWAM by $2.54$ and $1.68$ percentage points, respectively.

\begin{table}[htbp]
\centering\small
\caption{\textbf{LIBERO-Plus perturbation results across training seeds (\%).} Each method uses three training seeds (42, 43, 44) and three evaluation seeds (42, 43, 44) per checkpoint.}
\label{tab:multiseed_axes}
\setlength{\tabcolsep}{7pt}
\begin{tabular}{@{}lrrrr@{}}
\toprule
Perturbation & ImageWAM & DirectAlign & Grounding-only & Gae-WAM\\
\midrule
Camera & 76.66 & 75.37 & 76.90 & 79.20\\
Robot & 47.53 & 46.37 & 48.90 & 49.20\\
Language & 90.23 & 88.67 & 89.42 & 90.35\\
Light & 95.86 & 94.00 & 96.21 & 95.99\\
Background & 86.33 & 81.98 & 86.53 & 86.84\\
Noise & 94.75 & 90.85 & 94.26 & 95.16\\
Layout & 79.88 & 78.11 & 80.18 & 80.58\\
\midrule
Overall & 80.84 & 78.65 & 80.99 & 81.76\\
\bottomrule
\end{tabular}
\end{table}

\subsection{Contribution of Cross-Branch Consistency}
\label{supp:grounding}
Grounding-only supervises both geometric action effect predictors with the full 2D+3D reference. Gae-WAM adds cross-branch consistency between the two predictions. Both methods use three independently trained final checkpoints with training seeds 42, 43, and 44, each evaluated with seeds 42, 43, and 44.

\paragraph{Performance across training seeds.}
The complete objective achieves $81.76\%$ pooled success on LIBERO-Plus ($73{,}806/90{,}270$), compared with $80.99\%$ for Grounding-only ($73{,}113/90{,}270$), a gain of $0.77$ percentage points.
On standard LIBERO, Gae-WAM and Grounding-only achieve $8{,}789/9{,}000$ and $8{,}788/9{,}000$ successes, respectively, a difference of one successful rollout.
Their standard LIBERO differences vary across training seeds: $-0.07$, $+0.30$, and $-0.20$ percentage points.

\begin{table}[t]
\centering
\caption{\textbf{Contribution of cross-branch consistency on LIBERO-Plus (\%).} Results pool three training seeds (42, 43, 44), each evaluated with three seeds (42, 43, 44). $\Delta$ is Gae-WAM minus Grounding-only in percentage points, computed before rounding.}
\label{tab:grounding_three_seeds}
\small
\setlength{\tabcolsep}{7pt}
\begin{tabular}{@{}lrrr@{}}
\toprule
Perturbation & Grounding-only & Gae-WAM & $\Delta$\\
\midrule
Camera & 76.90 & 79.20 & +2.29\\
Robot & 48.90 & 49.20 & +0.30\\
Language & 89.42 & 90.35 & +0.93\\
Light & 96.21 & 95.99 & -0.21\\
Background & 86.53 & 86.84 & +0.31\\
Noise & 94.26 & 95.16 & +0.90\\
Layout & 80.18 & 80.58 & +0.39\\
\midrule
Overall & 80.99 & 81.76 & +0.77\\
\bottomrule
\end{tabular}
\end{table}

\paragraph{Perturbation results.}
Camera-view success increases from $76.90\%$ to $79.20\%$ with cross-branch consistency ($+2.29$ percentage points). Table~\ref{tab:grounding_three_seeds} reports all seven perturbation axes.

\subsection{Representation Ablations at a Fixed Training Seed}
\label{supp:perseed}
Table~\ref{tab:sixmethod_perseed} compares six methods trained with seed 42 and evaluated with seeds 42, 43, and 44. Each method uses the same trained checkpoint across these evaluations.
\begin{table}[htbp]
\centering
\caption{\textbf{Six-method results by evaluation seed (\%).} All methods use training seed 42 and the final step-34,720 checkpoint. Each seed contributes 1,000 LIBERO and 10,030 LIBERO-Plus rollouts per method.}
\label{tab:sixmethod_perseed}
\small
\begin{tabular}{lrrrrrr}
\toprule
& \multicolumn{3}{c}{LIBERO} & \multicolumn{3}{c}{LIBERO-Plus}\\
Method & 42 & 43 & 44 & 42 & 43 & 44\\
\midrule
ImageWAM & 98.00 & 97.70 & 98.10 & 80.54 & 79.99 & 80.40\\
DirectAlign & 97.20 & 98.20 & 97.10 & 80.76 & 81.03 & 81.09\\
FullAlign & 97.60 & 98.10 & 97.30 & 81.01 & 81.25 & 80.32\\
2D-only & 98.30 & 97.00 & 97.30 & 80.41 & 80.83 & 80.91\\
Grounding-only & 98.00 & 98.40 & 98.10 & 80.40 & 80.94 & 80.57\\
\rowcolor{oursrow}
Gae-WAM & 98.20 & 97.60 & 98.50 & 81.28 & 81.32 & 80.96\\
\bottomrule
\end{tabular}
\end{table}

At training seed 42, adding the observation-derived 3D reference yields 17 additional successes over 2D-only on standard LIBERO ($+0.57$ percentage points), pooling evaluation seeds 42, 43, and 44.

\subsubsection{Task Suites and Difficulty}
\label{supp:sixmethods}

We report six methods using their final step-34,720 checkpoints trained with seed 42. Each checkpoint is evaluated with seeds 42, 43, and 44. The tables below pool successful and total rollouts across these evaluations.

\begin{table}[H]
\centering
\caption{\textbf{Standard LIBERO by suite at training seed 42.} Success rates (\%) pool evaluation seeds 42, 43, and 44. Bold marks each column maximum.}
\label{tab:six_standard_suites}
\small
\setlength{\tabcolsep}{5pt}
\begin{adjustbox}{max width=\linewidth}
\begin{tabular}{@{}lrrrrr@{}}
\toprule
Method & Spatial & Object & Goal & Long & Overall\\
Trials per method & 750 & 750 & 750 & 750 & 3,000\\
\midrule
ImageWAM & 97.47 & 99.60 & 98.40 & 96.27 & 97.93\\
DirectAlign & 98.00 & 99.60 & 97.07 & 95.33 & 97.50\\
FullAlign & 96.67 & \textbf{99.73} & 98.40 & 95.87 & 97.67\\
2D-only & 97.20 & 99.60 & 97.33 & 96.00 & 97.53\\
Grounding-only & 97.60 & 99.60 & \textbf{99.07} & \textbf{96.40} & \textbf{98.17}\\
\rowcolor{oursrow}
\textbf{Gae-WAM} & \textbf{98.53} & \textbf{99.73} & 98.13 & 96.00 & 98.10\\
\bottomrule
\end{tabular}
\end{adjustbox}
\end{table}

\begin{table}[H]
\centering
\caption{\textbf{LIBERO-Plus by original task suite at training seed 42.} Success rates (\%) pool evaluation seeds 42, 43, and 44. Bold marks each column maximum.}
\label{tab:six_plus_suites}
\small
\setlength{\tabcolsep}{5pt}
\begin{adjustbox}{max width=\linewidth}
\begin{tabular}{@{}lrrrrr@{}}
\toprule
Method & Spatial & Object & Goal & Long & Overall\\
Trials per method & 7,206 & 7,554 & 7,773 & 7,557 & 30,090\\
\midrule
ImageWAM & 86.34 & 83.77 & 74.09 & 77.49 & 80.31\\
DirectAlign & 86.48 & 84.01 & \textbf{77.61} & 76.08 & 80.96\\
FullAlign & 85.94 & 85.28 & 75.56 & 77.04 & 80.86\\
2D-only & 85.25 & 84.83 & 75.57 & \textbf{77.57} & 80.71\\
Grounding-only & 86.15 & \textbf{85.88} & 74.10 & 76.86 & 80.63\\
\rowcolor{oursrow}
\textbf{Gae-WAM} & \textbf{88.07} & 83.27 & 77.14 & 76.70 & \textbf{81.18}\\
\bottomrule
\end{tabular}
\end{adjustbox}
\end{table}

\begin{table}[H]
\centering
\caption{\textbf{LIBERO-Plus by annotated difficulty at training seed 42.} Success rates (\%) pool evaluation seeds 42, 43, and 44. Bold marks each column maximum.}
\label{tab:six_plus_difficulty}
\small
\setlength{\tabcolsep}{5pt}
\begin{adjustbox}{max width=\linewidth}
\begin{tabular}{@{}lrrrrrr@{}}
\toprule
Method & Level 1 & Level 2 & Level 3 & Level 4 & Level 5 & Unlabelled\\
Trials per method & 4,932 & 6,606 & 6,282 & 5,658 & 6,249 & 363\\
\midrule
ImageWAM & 92.94 & 91.66 & 82.28 & 77.31 & 58.36 & 92.56\\
DirectAlign & 92.94 & \textbf{92.14} & 84.78 & 78.30 & 57.15 & \textbf{99.72}\\
FullAlign & 92.62 & 91.52 & 84.02 & 77.80 & 58.81 & 99.45\\
2D-only & 92.96 & 91.72 & 83.57 & 78.05 & 58.12 & 95.04\\
Grounding-only & \textbf{93.11} & 91.42 & 84.15 & 77.06 & 58.07 & 98.35\\
\rowcolor{oursrow}
\textbf{Gae-WAM} & 92.46 & 91.95 & \textbf{84.80} & \textbf{78.33} & \textbf{58.86} & 98.35\\
\bottomrule
\end{tabular}
\end{adjustbox}
\end{table}

The difficulty groups follow the benchmark annotations.

\subsubsection{Perturbation Axes}
\label{supp:axes}
\paragraph{Shared representations at training seed 42.}
Table~\ref{tab:perturbation_differences} compares Gae-WAM with all five controls at training seed 42, pooling evaluation seeds 42, 43, and 44.
Positive values indicate higher success for Gae-WAM. Rates and differences are computed from successful and total rollouts before rounding to two decimal places.
\begin{table}[t]
\centering
\caption{\textbf{LIBERO-Plus perturbation differences at training seed 42.} Values are Gae-WAM minus each control in percentage points, pooling three evaluation seeds (42, 43, 44) of one trained checkpoint per method.}
\label{tab:perturbation_differences}
\small
\setlength{\tabcolsep}{5pt}
\begin{adjustbox}{max width=\linewidth}
\begin{tabular}{lrrrrr}
\toprule
Axis & ImageWAM & DirectAlign & FullAlign & 2D-only & Grounding-only\\
\midrule
Background & -0.65 & +1.70 & -1.80 & -2.29 & +0.65\\
Camera & +3.88 & +2.36 & +4.84 & +4.19 & +3.77\\
Language & -2.13 & -1.71 & -5.29 & -2.43 & -0.85\\
Light & -0.58 & -0.76 & -1.69 & +0.38 & -0.58\\
Layout & +1.31 & +0.20 & +2.34 & +1.29 & -0.39\\
Robot & +3.23 & +0.04 & +1.51 & +0.82 & +0.32\\
Noise & +0.12 & -0.12 & +1.02 & +0.33 & +0.52\\
\bottomrule
\end{tabular}
\end{adjustbox}
\end{table}

\paragraph{Task-suite comparison at training seed 42.}
\label{supp:stats}
Table~\ref{tab:grounding_breakdown} compares the checkpoints trained with seed 42, pooling successful and total rollouts across evaluation seeds 42, 43, and 44.
Suite rows group LIBERO-Plus perturbation instances by their original LIBERO suite.
The pooled gain combines higher success on Spatial- and Goal-suite tasks with lower success on Object- and Long-suite tasks.

\begin{table}[t]
\centering
\caption{\textbf{Cross-branch consistency at training seed 42: overall, camera-view, and task-suite results.}
All rows use one trained checkpoint per method and pool LIBERO-Plus evaluations with seeds 42, 43, and 44.
Differences are Gae-WAM minus Grounding-only in percentage points.}
\label{tab:grounding_breakdown}
\small
\setlength{\tabcolsep}{8pt}
\begin{tabular}{@{}lr@{}}
\toprule
Evaluation subset & $\Delta$\\
\midrule
Overall & $+0.548$\\
Camera perturbations & $+3.773$\\
\midrule
Spatial-suite tasks & $+1.915$\\
Object-suite tasks & $-2.608$\\
Goal-suite tasks & $+3.036$\\
Long-suite tasks & $-0.159$\\
\bottomrule
\end{tabular}
\end{table}

\subsection{Comparison of Geometric Reference Sources}
\label{supp:gt3d}
\paragraph{Five-method comparison.}
We compare ImageWAM, DirectAlign, 2D-only, GT-3D, and Gae-WAM to examine how shared supervision and the source of the 3D reference affect manipulation performance. ImageWAM provides the base image--action training objective; DirectAlign couples learned low-dimensional predictions; 2D-only grounds both branches in target projection changes. GT-3D and Gae-WAM additionally supervise displacement in world coordinates, using simulator-derived and observation-reconstructed references, respectively. Their comparison examines how the source of spatial supervision affects the benefit of the shared geometric action effect representation.

\begin{table}[t]
\centering
\caption{\textbf{Shared supervision and 3D reference source (\%).} Final step-34,720 checkpoints with training seed 42 and evaluation seed 42. Standard LIBERO uses 1,000 rollouts; LIBERO-Plus uses 10,030. Rates pool successful/total rollouts; bold marks the column maximum.}
\label{tab:gt3d}
\small
\setlength{\tabcolsep}{5pt}
\begin{adjustbox}{max width=\linewidth}
\begin{tabular}{@{}llrr@{}}
\toprule
Method & Shared target & Standard LIBERO & LIBERO-Plus\\
\midrule
ImageWAM & Base image--action objective & 98.00 & 80.54\\
DirectAlign & Learned low-dimensional features & 97.20 & 80.76\\
2D-only & Per-view 2D object changes & \textbf{98.30} & 80.41\\
GT-3D & 2D + simulator-derived 3D & 97.80 & \textbf{81.65}\\
\rowcolor{oursrow}
Gae-WAM & 2D + reconstructed 3D & 98.20 & 81.28\\
\bottomrule
\end{tabular}
\end{adjustbox}
\end{table}

\paragraph{Geometric supervision and task performance.}
On LIBERO-Plus with evaluation seed 42, Gae-WAM achieves $81.28\%$ success, compared with $80.54\%$ for ImageWAM, $80.76\%$ for DirectAlign, and $80.41\%$ for 2D-only. GT-3D reaches $81.65\%$ ($8{,}189/10{,}030$ successful rollouts), $0.37$ percentage points above Gae-WAM. On Standard LIBERO, 2D-only achieves $98.30\%$, Gae-WAM $98.20\%$, and GT-3D $97.80\%$.

\paragraph{Choice of the reference source.}
We adopt observation-derived displacement to construct geometric action effect supervision from recorded manipulation demonstrations.
GT-3D accesses target-object positions through the simulator's state interface.
Obtaining an equivalent direct reference for physical demonstrations requires measurements or annotations of the object's world-coordinate positions at the two endpoints.
Gae-WAM estimates this displacement from current--endpoint target masks and camera calibration, using the same observations that supply its per-view 2D reference.
This provides a common procedure for constructing the full 2D+3D training target from multi-view demonstrations in simulation and on real robots, with dataset-specific camera geometry described in Appendix~\ref{supp:teacher}.
Validity indicators exclude unavailable geometric coordinates, and confidence weights control their contribution to supervision.

\subsection{RoboTwin Success by Task Type}
\label{supp:robotwin_types}

We group the 50 RoboTwin2.0 tasks into nine categories according to their manipulation operations. For each task, we pool 100 Clean and 100 Randomized trials, yielding 200 trials per method. For a category containing $n$ tasks, its success rate is the total number of successes divided by $200n$. Table~\ref{tab:robotwin_types} reports the difference between Gae-WAM and ImageWAM under this aggregation. Across all tasks, ImageWAM achieves $4{,}676/10{,}000$ successes ($46.76\%$) and Gae-WAM achieves $4{,}723/10{,}000$ ($47.23\%$).

\begin{table}[t]
\centering
\caption{\textbf{RoboTwin2.0 success by task type, pooling Clean and Randomized.} Each task contributes 200 trials per method. $\Delta$ is Gae-WAM minus ImageWAM in percentage points; net successes give the corresponding difference in successful rollouts.}
\label{tab:robotwin_types}
\small
\setlength{\tabcolsep}{4pt}
\renewcommand{\arraystretch}{1.12}
\begin{adjustbox}{max width=\linewidth}
\begin{tabular}{@{}lrrrr@{}}
\toprule
Task type & Tasks & Trials/method & $\Delta$ & Net successes\\
\midrule
Transport, placement, and storage & 24 & 4,800 & +1.15 & +55\\
Stacking and sorting & 6 & 1,200 & +1.25 & +15\\
Explicit bimanual handovers & 2 & 400 & +0.50 & +2\\
Grasping, lifting, and reorientation & 6 & 1,200 & -0.83 & -10\\
Bottle shaking & 2 & 400 & +1.25 & +5\\
Trash dumping & 1 & 200 & +6.50 & +13\\
Tool use and alignment & 3 & 600 & -1.50 & -9\\
In-place pressing and contact & 3 & 600 & +0.17 & +1\\
Articulated-object manipulation & 3 & 600 & -4.17 & -25\\
\midrule
\rowcolor{oursrow}
\textbf{All tasks} & \textbf{50} & \textbf{10,000} & \textbf{+0.47} & \textbf{+47}\\
\bottomrule
\end{tabular}
\end{adjustbox}
\end{table}

\paragraph{Category contributions.}
Transport, placement, and storage contribute 55 additional successes, and stacking and sorting contribute 15. Explicit bimanual handovers, bottle shaking, trash dumping, and in-place contact contribute another 21 in total. Articulated-object manipulation and tool use and alignment decrease by 4.17 and 1.50 percentage points, respectively. Across all nine categories, the net gain is 47 successes.

\paragraph{Task details.}
The object-in-basket task includes placing the object inside the basket and lifting the basket; it contributes 27 additional successes across the two conditions. Trash dumping contributes 13, and the remaining 48 tasks contribute seven in total. Articulated-object tasks include opening a microwave and operating a switch; tool-use tasks include hammering, stamping, and scanning. For the two bottle-shaking tasks, the benchmark success criterion is based on object lift height.

%% file: sections/supp_behavior.tex
\section{Behavioral and Geometric Analyses}
\label{supp:behavior}

\subsection{Target-Region Attention}
\label{supp:attention}
\begin{figure}[!htbp]
\centering
\includegraphics[width=0.98\linewidth,height=14cm,keepaspectratio]{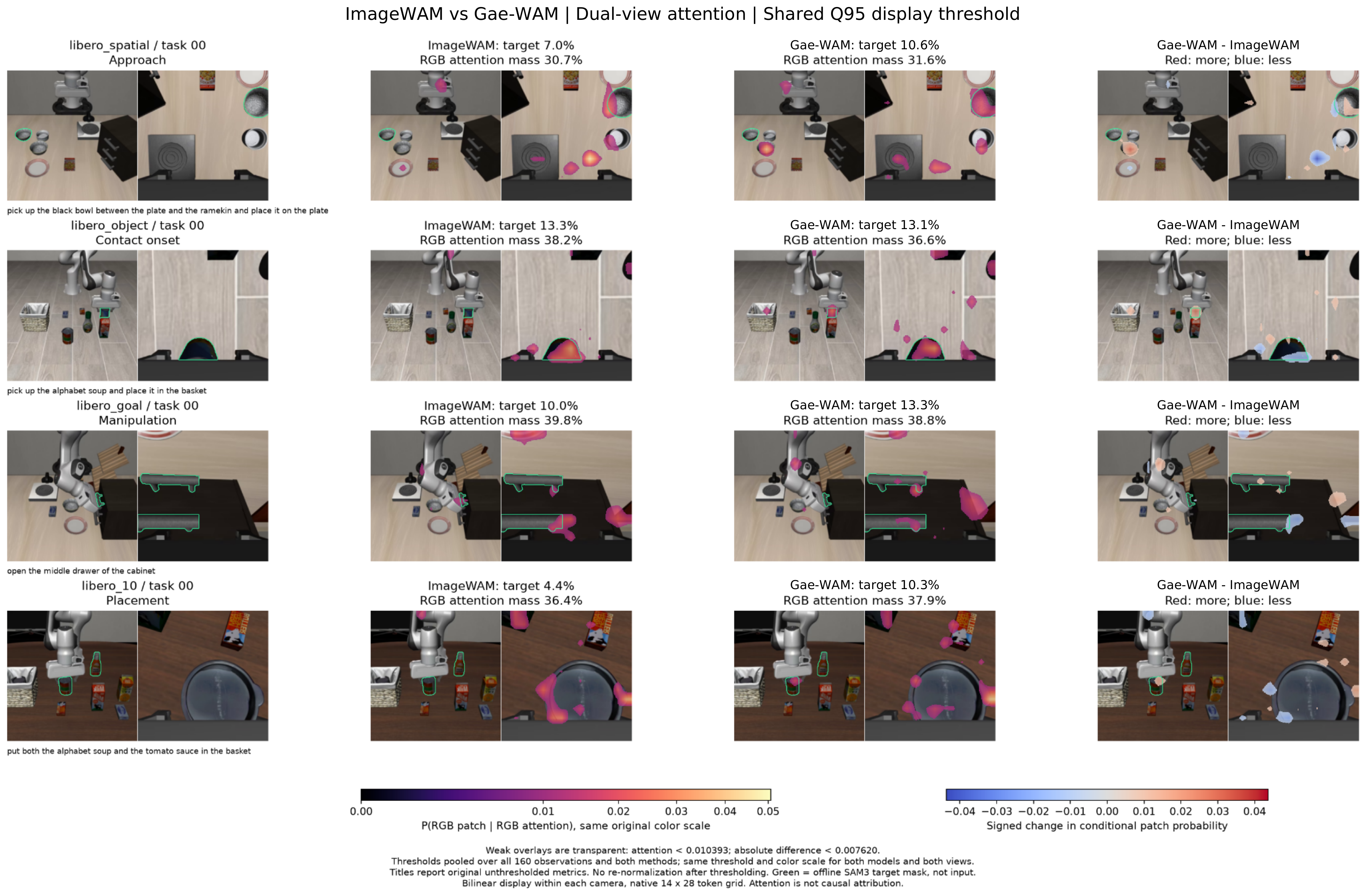}
\caption{Representative RGB-patch attention maps from ImageWAM and Gae-WAM. Both models use the same Q95 display threshold. Target-region fractions are computed from the raw attention weights; Q95 controls which patches are displayed.}
\end{figure}

In representative bowl-picking, drawer-opening, and placement states, attention mass in the target region changes from 7.0\%$\rightarrow$10.6\%, 10.0\%$\rightarrow$13.3\%, and 4.4\%$\rightarrow$10.3\%, respectively. The contact-onset example changes from 13.3\%$\rightarrow$13.1\%. Gae-WAM allocates more attention to the target region in the first three examples, with similar allocation in the contact-onset example.

\FloatBarrier
\subsection{Action Response to Camera Changes}
\label{supp:consistency}
\label{supp:camera_probe}
We examine how camera changes affect the policy's action commands at a fixed physical state. This probe complements the closed-loop viewpoint evaluations by measuring translation, rotation, and gripper responses under controlled changes in visual input.

\paragraph{Evaluation protocol.}
The probe uses the final step-34,720 checkpoints of ImageWAM, Grounding-only, 2D-only, and Gae-WAM, trained with seed 42. We select 80 states from 40 LIBERO tasks using demonstration metadata, with one contact-onset and one active-manipulation state per task. The states were selected before running the camera-intervention probe. Inference uses deployment preprocessing and action denormalization, BF16 precision, a 512-token Qwen context, 10 denoising steps, and inference seed 42. Statistics average the two stages within each task and then weight the 40 tasks equally.

\paragraph{Fixed-state intervention.}
For each state, we render the nominal external camera and two alternatives at the 25th and 75th percentile positions of the canonically ordered official Camera Viewpoints configurations for that task. These interventions vary external-camera rotation, pitch, and zoom while preserving the physical state, wrist image, and proprioception. The target remains visible in all 240 observations, with a minimum area of 28 pixels at model-input resolution. Each model receives the same observations, producing $80\times3\times4=960$ action chunks of shape $16\times7$.

\paragraph{Command-space measurements.}
We analyze the first 12 commands, corresponding to the executed prefix before replanning. After clipping and scaling by the operational-space controller, let $u_{s,k}^{(v)}$, $\omega_{s,k}^{(v)}$, and $g_{s,k}^{(v)}$ denote translation increments, rotation increments, and gripper commands at state $s$ and command $k$, with $v=0$ denoting the nominal view. We measure
\begin{align}
D_{\mathrm{trans}}(s)&=\frac{1}{24}\sum_{v=1}^{2}\sum_{k=1}^{12}\|u_{s,k}^{(v)}-u_{s,k}^{(0)}\|_2,\\
D_{\mathrm{rot}}(s)&=\frac{1}{24}\sum_{v=1}^{2}\sum_{k=1}^{12}\|\omega_{s,k}^{(v)}-\omega_{s,k}^{(0)}\|_2,\\
D_{\mathrm{grip}}(s)&=\frac{1}{24}\sum_{v=1}^{2}\sum_{k=1}^{12}\mathbf{1}[g_{s,k}^{(v)}\ne g_{s,k}^{(0)}].
\end{align}
Translation and rotation drift are expressed in mm/command and degrees/command. Nominal-view distances to demonstration commands describe action fidelity, and the norm of the across-state standard deviation of mean nominal translation commands measures response spread across physical states.

\begin{figure}[!htbp]
\centering
\includegraphics[width=\linewidth]{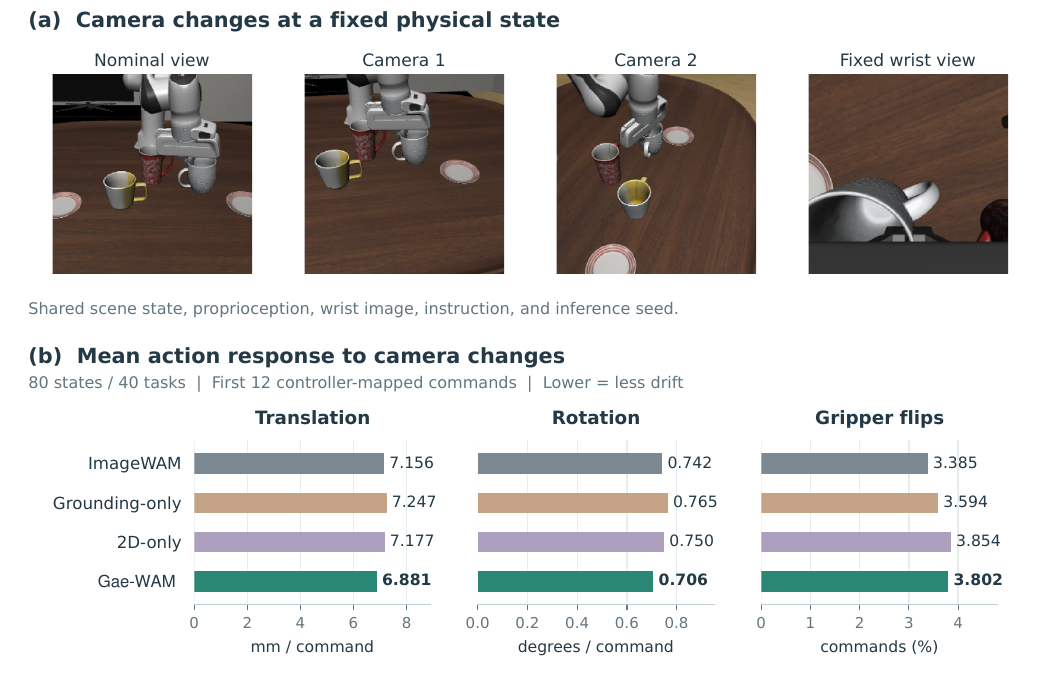}
\caption{\textbf{Action response to camera changes.} Top: three external-camera views of the same physical state and the fixed wrist view. Bottom: task-weighted mean translation drift, rotation drift, and gripper-flip rate across 80 states from 40 tasks. Each measurement uses the first 12 controller-mapped commands. Paired differences and nominal-view control measurements appear in Table~\ref{tab:supp_camera_statistics}.}
\label{fig:supp_camera_probe}
\end{figure}

\paragraph{Motion-command response.}
Gae-WAM has mean translation and rotation drift of $6.881$ mm/command and $0.706$ degrees/command, compared with $7.156$ and $0.742$ for ImageWAM and $7.247$ and $0.765$ for Grounding-only (Figure~\ref{fig:supp_camera_probe}). The paired reductions relative to Grounding-only are $0.366$ mm/command and $0.058$ degrees/command. Table~\ref{tab:supp_camera_statistics} reports the paired differences for all three controls.

\paragraph{Response across states and action channels.}
Gae-WAM retains an across-state translation spread of $30.945$ mm, within the $30.719$--$30.975$ mm range of the four policies. Its nominal distances to demonstration commands are $9.353$ mm/command and $1.150$ degrees/command, within the corresponding ranges of $9.266$--$9.476$ and $1.123$--$1.187$. Gripper-flip rates are $3.385\%$, $3.594\%$, $3.854\%$, and $3.802\%$ for ImageWAM, Grounding-only, 2D-only, and Gae-WAM, respectively.

\begin{table}[!htb]
\centering
\caption{\textbf{Camera-response statistics and nominal-view controls.}
All estimates use the same 80 states from 40 tasks.
Panel (a) reports mean distances to demonstration commands and across-state translation spread.
Panel (b) gives control-minus-Gae-WAM differences.
Gripper-flip differences are expressed in percentage points; other differences use the units shown in the table.}
\label{tab:supp_camera_statistics}
\small
\setlength{\tabcolsep}{4pt}
\begin{tabular}{lrrr}
\toprule
\multicolumn{4}{l}{\textbf{(a) Nominal-view controls}}\\
Method & Demo translation & Demo rotation & Response spread\\
 & (mm/command) & (${}^{\circ}$/command) & (mm)\\
\midrule
ImageWAM & 9.476 & 1.187 & 30.975 \\
Grounding-only & 9.266 & 1.123 & 30.813 \\
2D-only & 9.405 & 1.134 & 30.719 \\
Gae-WAM & 9.353 & 1.150 & 30.945 \\
\bottomrule
\end{tabular}
\par\medskip
\begin{tabular}{llr}
\toprule
\multicolumn{3}{l}{\textbf{(b) All paired comparisons with Gae-WAM}}\\
Metric & Control & Difference\\
\midrule
Translation drift (mm/command) & ImageWAM & $0.275$ \\
 & Grounding-only & $0.366$ \\
 & 2D-only & $0.296$ \\
\addlinespace[3pt]
Rotation drift (${}^{\circ}$/command) & ImageWAM & $0.036$ \\
 & Grounding-only & $0.058$ \\
 & 2D-only & $0.043$ \\
\addlinespace[3pt]
Gripper flips & ImageWAM & $-0.417$ \\
 & Grounding-only & $-0.208$ \\
 & 2D-only & $0.052$ \\
\addlinespace[3pt]
Demo translation (mm/command) & ImageWAM & $0.124$ \\
 & Grounding-only & $-0.087$ \\
 & 2D-only & $0.053$ \\
\addlinespace[3pt]
Demo rotation (${}^{\circ}$/command) & ImageWAM & $0.036$ \\
 & Grounding-only & $-0.027$ \\
 & 2D-only & $-0.017$ \\
\bottomrule
\end{tabular}
\end{table}

\clearpage
\subsection{Geometry Along a Manipulation Trajectory}
\label{supp:stage_geometry}

\begin{figure}[!htbp]
\centering
\includegraphics[width=0.91\linewidth]{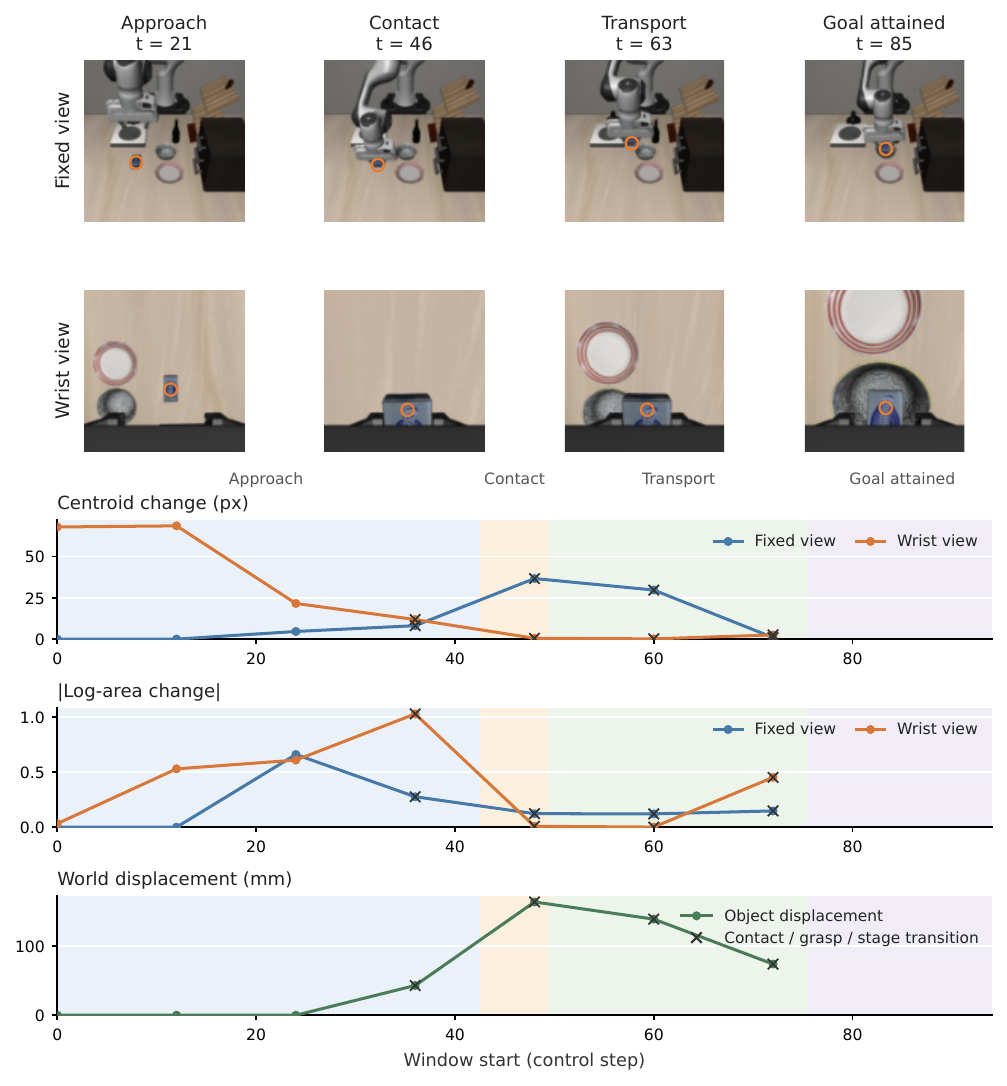}
\caption{\textbf{Geometry along a manipulation trajectory.}
Top: fixed-view and wrist-view observations, with circles marking target-mask centroids.
Bottom: per-view centroid-change magnitude, absolute log-area change, and world-frame object-displacement magnitude over 16-step windows.
The horizontal axis gives each window's start time; shaded regions mark stages at that time, and crosses mark windows containing contact, grasp, or stage transitions.
During approach, wrist-camera motion changes the target projection.
During transport, world-frame object displacement increases while the wrist-view projection is relatively stable.
World displacement is measured from the simulator body origin.
The final stage marks goal attainment in this example.}
\label{fig:supp_stage_geometry}
\end{figure}

Figure~\ref{fig:supp_stage_geometry} visualizes observations and measured geometry along a reference-action replay.
The example trajectory was selected before comparing policy outcomes.

\FloatBarrier
\subsection{Geometric Signals Across Stages}

The evaluation set contains six familiar LIBERO pick-and-place tasks with five unused demonstration initial conditions per task.
The evaluation trajectories are excluded from policy training.
Reference actions are replayed from each initial condition after the evaluator's 30-control stabilization period.
Reference-action replay reaches the task goal in 11 of the 30 trials.
Stage labels follow first target contact, stable bilateral grasp with object lift, and subsequent goal attainment or release.
Windows crossing stages are classified separately.

Table~\ref{tab:supp_stage_signals} summarizes windows contained within approach and transport.
During approach, wrist-view centroid changes have a median of 47.54 pixels, while fixed-view centroid changes and physical displacement have zero medians.
During transport, the corresponding medians are 0.99 pixels, 36.46 pixels, and 151.00 mm.

\input{diagnostics/stage_geometry/stage_signal_table}

Across all reference replays, 154 windows satisfy the strict stationary, non-contact criterion: no robot--target contact throughout the window, a maximum position span of 1 mm, and a maximum orientation span of $1^\circ$, including physics substeps.
Wrist-centroid change exceeds one pixel in all 124 windows with valid wrist visibility; fixed-view change exceeds one pixel in 18 of 154 valid windows.
Visible-mask geometry also responds to occlusion, so projected changes describe observed target geometry relative to a camera.

\subsection{Action-Conditioned Prediction and Local Behavior}
\label{supp:stage_diagnostics}

\paragraph{Evaluation protocol.}
We use the final step-34,720 checkpoints of ImageWAM, Grounding-only, and Gae-WAM, all trained with seed 42.
Reference replays supply 118 common states: 60 approach, 30 contact/grasp, 21 transport, and 7 placement/goal-stage states.
At approach states, candidate actions comprise reference commands, hold commands, a direction perturbation, and actions from the three policies.
Later stages use the three policy candidates.
Each candidate is executed from the same restored simulator and controller state for the full 16-step horizon, yielding 534 local executions.
Head prediction errors use these full-horizon outcomes; local behavior uses the first 12 controls, matching the deployment execution prefix.
These measurements are separate from closed-loop trajectories, which replan every 12 controls.

\paragraph{Action candidates and head inputs.}
The direction perturbation rotates the reference's XY translation commands by $90^\circ$, preserving the remaining commands.
Hold uses zero controller commands; the zero-change baseline instead predicts a zero effect vector.
Each head receives the same current-image context and the controller-effective action commands, converted using the training action normalization and gripper convention.

\paragraph{Effect and action-difference errors.}
Let $p_i=H_{\mathrm{action}}(c_s,N(a_i))$ and $e_i$ denote the predicted and measured effects of candidate $i$ at state $s$, with $N$ mapping the controller-effective commands to the head's training representation.
Measured effects use the complete 16-step execution.
For each geometric component $g$, we compute
\begin{equation}
\begin{aligned}
E_g^{\mathrm{effect}}(s,i)&=D_g(p_i-e_i),\\
E_g^{\mathrm{diff}}(s,i,j)&=D_g\bigl[(p_i-p_j)-(e_i-e_j)\bigr].
\end{aligned}
\label{eq:supp_action_difference_error}
\end{equation}
We enumerate all unordered pairs of distinct candidate labels within the same state.
For a component's normalized residual, $D_g$ is the Euclidean norm multiplied by 111.5 for each view's two centroid coordinates, absolute error for its log-area change, and the Euclidean norm multiplied by 200 for world displacement.
The respective units are pixels at $224\times224$ resolution, natural-log area ratio, and millimeters; each component is evaluated separately.
Each measured log-area change is clipped to $[-2,2]$ before forming differences; predictions and pair differences are not clipped.
The 2D measurements use visible simulator-instance masks; 3D uses world-frame body-origin displacement, whereas the training teacher uses reconstructed-centroid displacement.

\paragraph{Validity and aggregation.}
Stationary, non-contact pairs require both executions to have no robot--target contact and position and orientation spans no greater than 1\,mm and $1^\circ$ throughout the window, including physics substeps.
Each view additionally requires at least ten target-mask pixels at both endpoints of both executions.
Of 900 approach-state pairs, 806 satisfy the stationary, non-contact criterion.
All 806 have valid fixed-view and world-displacement measurements; 706 have valid wrist-view measurements.
For individual-effect errors, 337 executions satisfy this criterion, with 337 valid fixed-view and world measurements and 305 valid wrist measurements.
Missing measurements are excluded separately for each component.
Errors are averaged over valid actions or pairs within each state, states within each episode, episodes within each task, and finally equally across tasks.

\paragraph{Prediction accuracy.}
Table~\ref{tab:supp_stage_head_errors} reports all geometric components in stationary, non-contact approach executions.
Gae-WAM's wrist-centroid error is 15.75 pixels, compared with 37.81 for zero change and 15.92 for Grounding-only.
For action-difference responses at the same scene, these errors are 18.35, 34.02, and 18.44 pixels.
The paired Gae-WAM minus Grounding-only wrist-error differences are $-0.17$ pixels for effects and $-0.09$ pixels for action differences.
A context-only predictor produces identical estimates for different action candidates at the same scene.
The lower wrist-centroid action-difference error therefore indicates that the action head captures action-dependent changes in the target's projection.
Fixed-view and world-displacement predictions have larger errors than zero change on this subset.
World action-difference error remains 89.87 mm despite negligible physical target motion.

\input{diagnostics/stage_geometry/head_error_table}

\paragraph{Prediction across action conditions.}
Table~\ref{tab:supp_stage_action_conditions} separates wrist-centroid errors by candidate action.
Policy-generated actions yield errors of approximately 11--12 pixels, whereas direction-perturbed actions yield 36.29 pixels.
Hold commands yield 11.42 pixels compared with 4.37 pixels for zero change.

\input{diagnostics/stage_geometry/action_condition_table}

\paragraph{Closed-loop and stage-local behavior.}
Each policy succeeds in 30/30 paired closed-loop trials on this evaluation set.
The Gae-WAM minus ImageWAM difference in restricted completion time is $+1.43$ controls.
Table~\ref{tab:supp_stage_behavior} reports stage-local endpoints.
Placement/goal-stage coverage is limited to seven common states across four tasks.
Goal attainment and physical release are distinct events; the closed-loop stopping rule leaves no measurable post-release stability window for Gae-WAM in these trials.

\input{diagnostics/stage_geometry/behavior_table}

%% file: diagnostics/stage_geometry/stage_signal_table.tex
\begin{table}[!htbp]
\centering\small
\caption{\textbf{Median measured changes by stage.} Parentheses give the number of valid windows for each component. Windows crossing stages are excluded. Approach covers 30 episodes from six tasks; transport covers 17 episodes from five tasks.}
\label{tab:supp_stage_signals}
\setlength{\tabcolsep}{10pt}
\begin{tabular}{@{}lrrr@{}}
\toprule
Stage & Fixed centroid (px) & Wrist centroid (px) & World displacement (mm)\\
\midrule
Approach & 0.00 (105) & 47.54 (101) & 0.00 (105)\\
Transport & 36.46 (42) & 0.99 (42) & 151.00 (42)\\
\bottomrule\end{tabular}\end{table}

%% file: diagnostics/stage_geometry/head_error_table.tex
\begin{table}[!htbp]
\centering\small
\caption{\textbf{Action-head errors in stationary, non-contact approach windows.} Lower is better. All six candidate action types are included. Means use state/episode/task weighting.}
\label{tab:supp_stage_head_errors}
\setlength{\tabcolsep}{10pt}
\begin{tabular}{@{}lrrr@{}}
\toprule
Component & Zero change & Grounding-only & Gae-WAM\\
\midrule
\multicolumn{4}{@{}l}{\textit{Effect prediction}}\\
Fixed centroid (px) & 0.57 & 3.54 & 3.21\\
Wrist centroid (px) & 37.81 & 15.92 & 15.75\\
Fixed log-area & 0.089 & 0.090 & 0.090\\
Wrist log-area & 0.533 & 0.400 & 0.404\\
World displacement (mm) & 0.00 & 106.04 & 104.59\\
\addlinespace[3pt]
\multicolumn{4}{@{}l}{\textit{Action-difference response}}\\
Fixed centroid (px) & 0.62 & 4.65 & 4.18\\
Wrist centroid (px) & 34.02 & 18.44 & 18.35\\
Fixed log-area & 0.106 & 0.126 & 0.125\\
Wrist log-area & 0.482 & 0.395 & 0.402\\
World displacement (mm) & 0.00 & 92.12 & 89.87\\
\bottomrule\end{tabular}\end{table}

%% file: diagnostics/stage_geometry/action_condition_table.tex
\begin{table}[!htbp]
\centering\small
\caption{\textbf{Wrist-centroid prediction error by action condition (pixels).} All entries use stationary, non-contact approach executions. Columns identify predictors; rows identify the executed actions.}
\label{tab:supp_stage_action_conditions}
\setlength{\tabcolsep}{10pt}
\begin{tabular}{@{}lrrr@{}}
\toprule
Action condition & Zero change & Grounding-only & Gae-WAM\\
\midrule
Reference & 44.39 & 15.51 & 15.36\\
Hold & 4.37 & 11.95 & 11.42\\
Direction perturbation & 48.98 & 36.71 & 36.29\\
ImageWAM policy & 47.15 & 11.11 & 11.03\\
Grounding-only policy & 50.37 & 12.20 & 12.19\\
Gae-WAM policy & 48.41 & 12.05 & 12.07\\
\bottomrule\end{tabular}\end{table}

%% file: diagnostics/stage_geometry/behavior_table.tex
\begin{table}[!htbp]
\centering\small
\caption{\textbf{Paired local behavior over the first 12 controls.} Differences are Gae-WAM minus ImageWAM, averaged within each task and then across tasks. Positive values indicate more progress or a higher endpoint rate. The last row measures goal satisfaction, not post-release stability.}
\label{tab:supp_stage_behavior}
\setlength{\tabcolsep}{8pt}
\begin{tabular}{@{}lrr@{}}
\toprule
Endpoint & States & Difference\\
\midrule
Approach: distance reduction (mm) & 60 & -0.51\\
Contact/grasp: stable grasp (pp) & 30 & +3.33\\
Transport: grasp retained (pp) & 21 & +0.00\\
Placement/goal: goal satisfied (pp) & 7 & +12.50\\
\bottomrule\end{tabular}\end{table}

%% file: sections/supp_scope.tex
\section{Representation Scope and Extensions}
\label{supp:representation_scope}
The current geometric action effect representation captures projected centroid and area changes together with 3D translation.
It provides no explicit supervision for rotation, deformation, contact, or object relations.
These properties matter for interactions such as articulated-object manipulation and tool alignment, where Gae-WAM does not improve over ImageWAM.
Richer references based on object pose, contact states, and object--receptacle relations could better describe these interactions.
Intermediate observations could also capture changes within an action chunk.

Reference construction depends on target segmentation and camera calibration.
Occlusion, limited view coverage, and visual-hull discretization can reduce the accuracy of the reconstructed displacement.
Temporal fusion and confidence estimates that account for visibility and calibration could improve the reference used by both prediction branches.
Automatic target selection could simplify reference construction for new demonstrations.